%% file: submission.tex
\documentclass[10pt]{article} 
\usepackage{arxiv_preprint}

\input{math_commands.tex}

\usepackage[hidelinks]{hyperref}
\usepackage{url}
\usepackage{amsmath,amssymb,amsfonts}
\usepackage{amsthm}
\usepackage{algorithmic}
\usepackage{graphicx}
\usepackage{booktabs}
\usepackage{multirow}
\graphicspath{ {../} }
\usepackage{textcomp}
\usepackage{xcolor}
\usepackage{subcaption}
\usepackage{wrapfig}
\usepackage{tikz}
\usepackage{enumitem}
\usetikzlibrary{arrows.meta, positioning, fit, calc}

\newtheorem{definition}{Definition}
\newtheorem{theorem}{Theorem}
\newcommand{\doubleRule}{\par\hrule height 0.4pt\vskip 3pt\hrule height 0.4pt\par}

\title{Neural Null Spaces: From Local Jacobian Kernels to Classification}

\author{\name Shokorov Viacheslav \quad Egor Shvetsov \quad Aleksei Shestov \\
        Valeriya Kirova \quad Alexey Samosyuk}

\begin{document}

\doubleRule
\vspace{0.30in}
\maketitle
\fancyhead[L]{\small Neural Null Space}
\thispagestyle{empty}

\begin{abstract}
This paper proposes a geometric formalism for analyzing how deep neural networks solve classification tasks through the structure of their null spaces. 
Using existing notions from nonlinear geometry and linearization, we make the null-space intuition precise by describing global invariance through the full preimage of a fixed output representation and its local structure through the kernel of the Jacobian matrix.
On this basis, we formulate the hypothesis that a well-trained network not only separates classes but also transfers intra-class variations into its null spaces, thereby making the output invariant to inessential input changes. For ReLU networks, we show that within each activation cell the null space is affine and is determined by the kernel of the local linear operator. We also introduce the $\varepsilon$-tube as an approximate null space - a tool for analyzing and visualizing invariance zones in trained models. Finally, we discuss how depth, width, and architectural constraints influence null spaces and how these spaces connect to the geometry of the data manifold.
\end{abstract}
\doubleRule


\section{Introduction}

One of the fundamental questions in machine-learning theory is how deep neural networks solve the classification problems on complex, linearly non-separable data. Contemporary research identifies several major directions, each describing a separate aspect of this process. Previous work~\citep{Balestriero2018} on the local linearity of ReLU networks shows that a complex nonlinear mapping can be represented as a collection of local linear transformations. Studies of the Neural Collapse phenomenon~\citep{Papyan2020} demonstrate that, in the late stages of training, intra-class variability of features tends to zero, and the representations of objects from the same class collapse to common centers. Contrastive learning methods directly optimize the geometry of the representation space, pulling together objects of the same class and pushing apart those of different classes.

Despite the differences in the formalisms used, these results all point to a common effect: during training, the network gradually becomes invariant to intra-class variations, preserving only the features needed for inter-class separation~\citep{Shokorov2026Centering}. However, in the existing literature these phenomena are usually studied independently, and consequently a unified description of the mechanism underlying them is still lacking.

Recent work by \citet{Abedsoltan2026} challenges the view that feature learning
is governed by a single global low-dimensional predictive subspace. They show that MLPs can instead learn cluster-specific predictive directions, yielding locally low-dimensional representations whose union may span a high-dimensional space. Our framework gives the complementary local description: directions to which the predictor is first-order invariant form the Jacobian kernel. In their single-index setting, the predictive direction spans the Jacobian row space and its orthogonal complement is precisely the kernel. Thus local
low-dimensional prediction corresponds to local high-dimensional invariance.

Discerning the features that a network preserves from those it becomes invariant to allows us to disentangle the suppressed signal from the retained one. This raises the fundamental question of how the concept of a \emph{suppressed signal} can be formally defined, and how it depends on both the network architecture and the learning process. For example, for a linear classifier, the directions that do not affect the prediction can be easily found by computing the kernel of the linear transformation. In other words, these directions lie in the null space of the linear classifier.

The concept of the null space, borrowed from classical linear algebra and functional analysis, has over the past two decades actively found its way into other areas of science, including machine learning (ML). The null-space concept is a classical notion of linear algebra that continues to be actively studied in mathematics and related fields~\citep{Frittelli1997}. In recent years, this term has been increasingly used in machine learning as well. For instance, in Adam-NSCL~\citep{Wang2021}, optimization in the null space is applied to the continual learning problem: updates to the network parameters are restricted to the null space of the feature covariance, which makes it possible to balance the plasticity and stability of the model. In LoRA-Null~\citep{Tang2025}, adapters are initialized using the null space of the activations of a pretrained model in order to reduce catastrophic forgetting during fine-tuning. In the area of knowledge editing, the AlphaEdit~\citep{Fang2025AlphaEdit} method uses null-space constraints to trade off the error of updating knowledge against the error of preserving existing knowledge. Common to these works is that null-space analysis is applied to individual linear operators, such as covariance, activation, or weight matrices. Here we instead organize the corresponding global nonlinear invariance sets and local Jacobian kernels into a single end-to-end geometric description of the network mapping.

In the present work, we propose a geometric interpretation of the training process of deep neural networks based on a precise mathematical description of the null-space intuition commonly used in machine learning. Within the proposed approach, training is viewed as a sequential transfer of intra-class data variations into the null spaces of the transformations realized by the network. This perspective allows us to interpret the formation of invariant representations as a process of suppressing variations that are least relevant to the classification objective, while preserving those that contribute to separating the classes.




We therefore propose that neural representation learning can be understood as the formation of a local predictive--invariant geometry, in which task-relevant directions are preserved while task-irrelevant variations are progressively aligned with the network's local null spaces.

\textbf{Our main contributions are as follows: }
\begin{enumerate}[itemsep=2pt, topsep=2pt, parsep=0pt, leftmargin=*]
\item A geometric characterization of this predictive--invariant geometry:
locally predictive directions are associated with the Jacobian row space,
whereas locally invariant directions are described by its kernel.

    \item Formalizing a generalization of the classical null-space concept to nonlinear deep networks. The proposed formalism connects global nonlinear null spaces (full preimages of output representations) with local tangent null subspaces (kernels of Jacobian matrices).

    \item A unified theoretical foundation that brings together phenomena such as the local linearity of ReLU networks, neural representation collapse, and the invariances of contrastive learning - all through the lens of nonlinear null spaces

    \item Theoretical justification for the dual influence of architecture on the geometry of invariances: depth acts as an iterative process of accumulating null spaces, whereas width makes it possible to construct invariant directions beyond the original dimensionality of the data.

    \item The $\varepsilon$-tube as an analytical tool, that approximates null spaces in real trained models, enabling experimental visualization of invariance zones in classification tasks.
    
\end{enumerate}

\section{Related Work}
We identify deep connections and structural similarities across a wide range of empirical and theoretical deep learning phenomena that are traditionally studied in isolation. Our core objective is to synthesize these disparate observations under a single, unified mathematical framework based on the geometry of nonlinear null spaces. 

To maintain conciseness in the main body of the paper, we summarize the main research directions, topics, and key citations connected to our framework in Table~\ref{tab:related_work}. A comprehensive, detailed discussion of each literature topic, its limitations, and its precise relationship to our proposed approach is provided in Appendix~\ref{sec:extended_related_work}.

\begin{table}[h]
\caption{Taxonomy of literature topics unified under the proposed nonlinear null space framework.}
\label{tab:related_work}
\centering
\small
\renewcommand{\arraystretch}{1.4} 
\begin{tabular}{p{0.42\textwidth} p{0.52\textwidth}}
\hline
\textbf{Research Topic} & \textbf{Key References} \\
\hline
Local Linearity and the Cellular Structure of ReLU Networks & \citet{Montufar2014, Raghu2017, Hanin2019, Zhang2024} \\
Null Subspaces as a Mechanism of Invariance & \citep{Ravfogel2020, Adragni2009, Yadid2026SING} \\
Directional Stability of the Prediction & \citet{Salman2020, Islam2026NeuralExpansion} \\
Neural Collapse and the Collapse of Intra-Class Variability & \citet{Papyan2020, Tirer2022, Zhu2021, Han2022, Parker2023HiddenLayers} \\
Dimensional Collapse and Rank Control in SSL & \citep{Jing2022, Wang2020, Bardes2022, Zbontar2021} \\
The Role of Architectural Parameters: Width, Depth, Skip Connections & \citet{He2016ResNet, He2016Identity, Balduzzi2017, Orhan2020, Kidger2020} \\
Proxy Metrics, MoCo, BYOL, and the Manifold of Centroids & \citet{Kim2020, He2020, Grill2020} \\
The Information Bottleneck Method and Training Dynamics & \citet{Tishby2000, ShwartzZiv2017, Saxe2014} \\
Other Directions: Gating, Random Projections, Uncertainty Estimation & \citet{Dauphin2017, Achlioptas2003, Louizos2018, Kurtz2020, Mickisch2020, Lee2018} \\
Local Predictive Representations and Neuron Specialization
& \citet{Abedsoltan2026} \\
\hline
\end{tabular}
\end{table}

\section{Theoretical Part}
\label{sec:theory}

\subsection{Formalizing the Null Space of a Neural Network}
\label{subsec:formalizing_null_space}

For linear operators, the null space is a fundamental concept. Neural networks, however, implement nonlinear mappings, so the classical definition must be generalized. A natural analogue is the preimage of an arbitrary point in the output space

Let a neural network define a smooth or piecewise‑smooth mapping
\[
f:\mathbb{R}^{d_{\mathrm{in}}}\to\mathbb{R}^{d_{\mathrm{out}}},
\]
where $\mathbb{R}^{d_{\mathrm{in}}}$ is the input feature space and $\mathbb{R}^{d_{\mathrm{out}}}$ is the output representation space.

To describe the corresponding global invariance set for a nonlinear mapping, we fix a target output vector \(y_0\in\mathbb{R}^{d_{\mathrm{out}}}\).

\begin{definition}[\textbf{Global nonlinear null space}]
The \emph{global nonlinear null space} of the mapping \(f\) with respect to the target value \(y_0\) is the full preimage of the point \(y_0\):
\[
\mathcal N_{y_0}(f)
=
f^{-1}(y_0)
=
\{x\in\mathbb{R}^{d_{\mathrm{in}}}\mid f(x)-y_0=\mathbf{0}\}.
\]
\end{definition}

In the deep learning literature, geometric sets of the form $f^{-1}(y_0)$ are traditionally studied in terms of differential topology as \emph{invariant manifolds}~ or \emph{neural level sets}~\cite{Atzmon2019LevelSets}. In this work, we use the term \emph{global nonlinear null space} as an operator-oriented label for this existing mathematical object, emphasizing its role as a set of inputs that are indistinguishable with respect to a fixed network output. This terminology is used to connect the global nonlinear invariance set with the exact local kernel of the Jacobian.

In the general nonlinear case, $\mathcal{N}_{y_0}(f)$ is not a linear subspace. However, under the regular value condition of Constant-Rank Level Set Theorem~\citep{Lee2013Smooth}, that is, if
\[
\operatorname{rank}J_f(x)=d_{\mathrm{out}},\qquad \forall x\in\mathcal N_{y_0}(f),
\]
the set \(\mathcal N_{y_0}(f)\) is a smooth piecewise-linear complex of the space \(\mathbb R^{d_{\mathrm{in}}}\) of dimension
\[
\dim \mathcal N_{y_0}(f)
=
d_{\mathrm{in}}-d_{\mathrm{out}}.
\]

To analyze the local structure of this set, consider the linearization of the mapping \(f\) in a neighborhood of a point \(x\):
\[
f(x+\Delta x)
=
f(x)+J_f(x)\Delta x+o(\|\Delta x\|),
\]
where
\[
J_f(x)=\frac{\partial f}{\partial x}\in\mathbb{R}^{d_{\mathrm{out}}\times d_{\mathrm{in}}}
\]
is the Jacobian matrix of the mapping \(f\).

\begin{definition}[\textbf{Local tangent null subspace}]
The \emph{local tangent null subspace} of the mapping $f$ at a point $x$ is the kernel of its linear Jacobian operator:
\begin{equation}
\ker J_f(x)
=
\{\Delta x\in\mathbb{R}^{d_{\mathrm{in}}}\mid J_f(x)\Delta x=\mathbf{0}\}.
\label{eq:local_null_space}
\end{equation}
\end{definition}

Unlike the global nonlinear set \(\mathcal N_{y_0}(f)\), the set $\ker J_f(x)$ is a linear vector subspace of \(\mathbb{R}^{d_{\mathrm{in}}}\). At regular points of the global null manifold, the local kernel of the Jacobian coincides with its tangent space: $T_x \mathcal{N}_{y_0}(f) = \ker J_f(x)$~\citep{Lee2013Smooth}. However, since deep ReLU networks are piecewise-smooth, this equality holds strictly only within the open local regions where \(f\) is continuously differentiable.

Consequently, any small displacement of the input $\Delta x \in \ker J_f(x)$ leaves the output of the model invariant to first order:
\begin{equation}
f(x + \Delta x) = f(x) + o(\|\Delta x\|).
\label{eq:first_order_invariance}
\end{equation}
The kernel of $\ker J_f(x)$ therefore consists of the directions the model is locally invariant to.



\paragraph{Relation to local predictive representations.}
The cluster-specific single-index model of \citet{Abedsoltan2026},
$h_c(x)=g_c(\langle x,u_c\rangle)$, is a rank-one instance of this geometry.
Whenever $g_c'(\langle x,u_c\rangle)\neq0$,
\[
J_{h_c}(x)=g_c'(\langle x,u_c\rangle)u_c^\top,
\qquad
\ker J_{h_c}(x)=u_c^\perp.
\]
Thus their locally predictive direction and our local invariant subspace are
orthogonal components of the same local geometry.

In the deep learning literature, properties of this local operator have been studied for outlier detection~\citep{Cook2020} and in terms of a network's blindness to uninformative features. The geometric SING method~\citep{Yadid2026SING}, for instance, shows that the null space of a trained classifier's linear head carries semantic noise such as background textures or illumination, which the final representation is then invariant to. Our formalism generalizes these observations, providing a mathematical tool for end-to-end analysis of invariances.

Consider a classification task with $M$ disjoint classes. Let an ideal classifier map every object of class $c \in \{1, \dots, M\}$ to fixed target representation vector $y_c$ (for example, the canonical basis one-hot vector $e_c \in \mathbb{R}^{d_{\mathrm{out}}}$). Then the set of objects of the given class \(\mathcal X_c\) is contained in the global null space with respect to \(y_c\):
\begin{equation}
\mathcal{X}_c \subseteq \mathcal{N}_{y_c}(f).
\label{eq:class_subcovering}
\end{equation}
Consequently, for any two objects of the same class $x_1, x_2 \in \mathcal{X}_c$ the equality $f(x_1) = f(x_2) = y_c$ holds identically.

On this basis we formulate the central theoretical thesis of this work: a well-trained neural network maximizes generalization by forcibly transferring semantically inessential changes into nonlinear null spaces, making the final output of the model invariant to intra-class perturbations. Within the proposed formalism, the training process of deep models is a geometric restructuring of representations in which intra-class variation directions become aligned with $\ker J_f(x)$ and are therefore locally annihilated, while inter-class discriminative directions are preserved.  To analyze the geometry of these variations, it is convenient to represent it as continuous trajectory between two same‑class points (Appendix~\ref{sec:smooth_trajectory}).

\subsection{The Piecewise-Linear Structure of ReLU Networks}
\label{subsec:relu_structure}

In the previous section, the null space was defined for an arbitrary nonlinear mapping. For further analysis, we use the fact that ReLU networks are piecewise-linear mappings. This makes it possible to study the geometry of the global null space through local linear approximations.

Consider a single-layer perceptron $y = \operatorname{ReLU}(Wx + b)$; then this function is represented as
\begin{equation*}
    \operatorname{ReLU}(Wx + b) = D(x) \cdot (Wx + b),
\end{equation*}
where \(D(x)\) is the diagonal activation matrix with
\[
D_{ii}(x)=
\begin{cases}
1,&(Wx+b)_i\ge0,\\
0,&(Wx+b)_i<0.
\end{cases}
\]
Thus the action of ReLU reduces to multiplication by a matrix and a linear shift. The pattern of nonzero elements of the matrix $D(x)$ defines the \emph{activation pattern of the neurons}.

\begin{definition}[\textbf{Activation cell} \citep{Montufar2014, Pascanu2014, Balestriero2018}]
An \emph{activation cell} (or linearity polytope) $\Omega_J$ is a maximal open connected set of points of the input space $\mathbb{R}^{d_{\text{in}}}$ on which the activation pattern of every neuron in all hidden layers of the model is constant. The cell is uniquely specified by a binary index vector $J \in \{0, 1\}^N$, where $N$ is the total number of hidden neurons of the network.
\end{definition}

From this definition, for any input $x \in \Omega_J$, the diagonal activation matrices of the hidden layers are constant: $D^{(l)}(x) = D_J^{(l)}$ for all $l \in \{1, \dots, L-1\}$. Consequently, inside the cell \(\Omega_J\) the ReLU nonlinearity reduces to multiplication by fixed binary diagonal matrices \(D_J^{(l)}\).

Consequently, inside the cell $\Omega_J$ a multilayer neural network $f: \mathbb{R}^{d_{\text{in}}} \to \mathbb{R}^{d_{\text{out}}}$ of depth $L$ reduces to a classical affine transformation, and the formula for expanding the composition of layers takes the form
\begin{equation}
f(x)
={}
W^{(L)}
\Big(
D_J^{(L-1)} W^{(L-1)}
\dots
\left(
D_J^{(1)}(W^{(1)}x+b^{(1)})
\right)
\dots
+
b^{(L-1)}
\Big)
+
b^{(L)}
={} A_Jx+c_J,
\label{eq:model_into_WD}
\end{equation}
where $\{W^{(l)}, b^{(l)}\}_{l=1}^L$ are the model parameters, and the matrix $A_J \in \mathbb{R}^{d_{\text{out}} \times d_{\text{in}}}$ is given by
\begin{equation}
A_J = W^{(L)} D_J^{(L-1)} W^{(L-1)} \cdots D_J^{(1)} W^{(1)},
\label{eq:matrix_A_J}
\end{equation}
while the shift vector $c_J \in \mathbb{R}^{d_{\text{out}}}$ is the result of sequentially passing the biases $\{b^{(l)}\}_{l=1}^L$ through the activated layers of the network.

The introduced formalism makes it possible to give a strict geometric meaning to the abstract regions of constant rank mentioned in the previous section. Inside each activation cell $\Omega_J$, the local tangent null subspace $\ker J_f(x)$ ceases to depend on the specific point $x$ and identically coincides with the kernel of the fixed linear-transformation matrix $A_J$:
\begin{equation}
\ker J_f(x) = \ker A_J = \left\{ v \in \mathbb{R}^{d_{\text{in}}} \;\middle|\; A_J v = \mathbf{0} \right\}.
\label{eq:polytope_kernel}
\end{equation}
Since in classification tasks the dimensionality of the output space is substantially smaller than that of the input ($d_{\text{out}} \ll d_{\text{in}}$), the linear operator $A_J$ performs a mapping with loss of dimensionality. Consequently, the subspace~\eqref{eq:polytope_kernel} is necessarily nontrivial, and its effective dimensionality, according to the rank--nullity theorem, is bounded from below: $\dim\ker A_J = d_{\text{in}} - \operatorname{rank}(A_J) \ge d_{\text{in}} - d_{\text{out}} > 0$.

The nullity may vary across cells, but the capacity for compression is strictly positive in every polytope. Thus, the local invariances of a ReLU network are flat and linear inside each cell. The cells themselves are bounded by neuron‑switching hyperplanes, which ``lock'' these flat null subspaces inside their respective polytopes.
A key open question is how these isolated kernels \(\ker A_J\) of varying dimensions are continuously matched and stitched together across cell boundaries.

For the numerical analysis and visualization of global invariant manifolds on real data, we introduce a relaxed notion of the $\varepsilon$-null space of the model with respect to the target output $y_0$:
\begin{equation}
    \mathcal{N}_\varepsilon(f, y_0) = \left\{ x \in \mathbb{R}^{d_{\text{in}}} \;\middle|\; \| f(x) - y_0 \|_2 < \varepsilon \right\},
\label{eq:real_eps_space}
\end{equation}
which we call an \emph{$\varepsilon$-tube}.

Thanks to piecewise affinity of the network, inside a single activation cell $\Omega_J$ the geometric shape of the set $\mathcal{N}_\varepsilon(f, y_0)$ reduces to a classical straight cylinder: its base is an $\varepsilon$-ball in the cokernel of the operator (the orthogonal complement $\ker A_J^\perp$), and its infinite generatrix is the local linear kernel $\ker A_J$ itself. Because adjacent cells intersect along codimension~1 faces, these local cylinders stitch together continuously. As a result, the global set $\mathcal{N}_\varepsilon(f, y_0)$ forms a single nonlinear tubular neighborhood~\citep{Lee2013Smooth}, along the longitudinal axis of which the network is completely ``blind'' to changes of the input. This geometric object is used in the experimental part to visualize null spaces.

\subsection{Null Spaces of Adjacent Cells}

The input space \(\mathbb{R}^{d_{\text{in}}}\) is partitioned into activation cells \(\Omega_J\) where \(f(x)=A_Jx+c_J\).
The faces of each convex polytope \(\Omega_J\) are hyperplanes where some pre‑activation is zero~\citep{Montufar2014, Balestriero2018}. Two cells \(\Omega_J\) and \(\Omega_{J'}\) are \emph{adjacent} (\(\Omega_J \sim \Omega_{J'}\)) if their activation codes differ in exactly one position: \(\|J - J'\|_1 = 1\). For adjacent cells, a key geometric property of the continuous matching of local null spaces can be proved.

\begin{theorem}[Kernel matching for adjacent cells]
\label{thm:kernel_matching}
Let the activation cells \(\Omega_J\) and \(\Omega_{J'}\) be adjacent, differing in exactly one neuron's activation. Then their local null subspaces \(\ker A_J\) and \(\ker A_{J'}\) intersect in a subspace of codimension at most \(1\) relative to each of them:
\[
\dim(\ker A_J\cap\ker A_{J'})
\ge
\max\left(\dim\ker A_J, \dim\ker A_{J'}\right)-1
\]
In other words, adjacent kernels differ by at most one direction.
\end{theorem}

The proof of Theorem~\ref{thm:kernel_matching} is provided in Appendix~\ref{sec:proof_theorem_1}.

Thus local null subspaces of adjacent cells are well‑matched, differing by at most one direction. This makes it possible to view the global null set $\mathcal{N}_{y_0}(f) = f^{-1}(y_0)$ as a piecewise‑affine assembly of fragments:
\begin{equation}
\mathcal{N}_{y_0}(f) \cap \Omega_J = \{x \in \Omega_J \mid A_J x + c_J = y_0 \}.
\label{eq:polytope_fragment_final}
\end{equation}

Inside each cell, the fragment is the intersection of the polytope \(\Omega_J\) with an affine subspace parallel to \(\ker A_J\). Theorem~\ref{thm:kernel_matching} guarantees that these fragments glue together coherently across boundaries. Thus, the global geometry of $\mathcal{N}_{y_0}(f)$ can be described as a piecewise-affine gluing of local null spaces. The connectivity of it depends on network parameters, the chosen \(y_0\), and the cell structure. We do not assume it a priori.

\paragraph{Formal verification.} The algebraic core of Theorem~\ref{thm:kernel_matching} is machine-checked in Lean~4; the development is in Appendix~\ref{sec:formal}.

\section{Influence of Architecture on Null Spaces}
\label{sec:neural_null_space}
\subsection{Mechanical Description of the Sequential Application of Layers}

To describe the process of forming null spaces across a sequence of layers, we use a mechanical analogy. Each hidden layer can be represented as an operator that acts like a brush: it ``sweeps'' the data points in certain directions, eliminating the variations that lie along the kernel of its linear transformation. The brush passes over the space, shifting points, and leaves behind an ``empty'' region where the original diversity has been erased. With each layer, the active region (where points are not yet merged) shrinks.

Consider the composition \(f = f_2 \circ f_1\) with \(f_1: \mathbb{R}^{d_\text{in}}\to\mathbb{R}^{d_\text{h}}\), \(f_2: \mathbb{R}^{d_\text{h}}\to\mathbb{R}^{d_\text{out}}\). If two distinct points \(h_1\neq h_2\) satisfy \(f_2(h_1)=f_2(h_2)=y\), then their preimages under \(f_1\) lie in different global null spaces of \(f_1\) but are merged into the same null space of \(f\):

\[
\mathcal N_y(f) = \bigcup_{h \in \mathcal N_y(f_2)} \mathcal N_h(f_1).
\]

Thus deeper layers merge null spaces from earlier layers. For a composition \(f=f_L\circ\dots\circ f_1\), this effect accumulates, enlarging global null spaces \(\mathcal N_y(f)\).

Locally, the Jacobian of the composition is

\[
J_f(x) = J_{f_L}(h^{(L-1)}) \cdots J_{f_1}(x).
\]
If at some layer \(k\) we have \(\Delta h^{(k-1)}\in\ker J_{f_k}(h^{(k-1)})\), then that perturbation is annihilated and does not propagate to later layers (to first order). Hence depth can be seen as a mechanism for sequentially accumulating local invariances.

On this basis we formulate a hypothesis: increasing the depth of the network promotes the enlargement of the global null spaces of the model \(\mathcal N_y(f)\) through the sequential expansion of the set of local directions that do not influence the final prediction.

\begin{figure}[h]
    \centering
    \includegraphics[width=\linewidth]{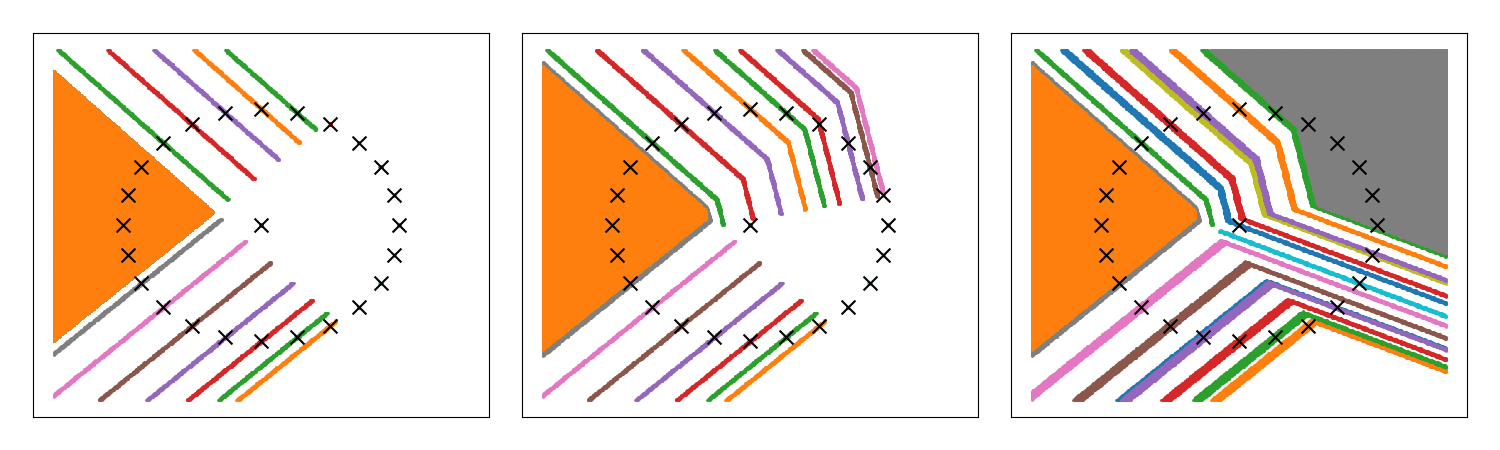}
    \caption{Merging null spaces through increased depth. Three fully connected layers (left to right) of the network of width 2 with ReLU. Top row: point shifts after each layer; bottom row: corresponding null spaces (\(\mathcal{N}_\varepsilon\)). With depth, the region not covered by null spaces shrinks, while null spaces become elongated, forming connected invariance zones.}
    \label{fig:depth_increase}
\end{figure}

\paragraph{Increasing the depth.} Let the dimensionality of the data (the number of orthogonal directions sufficient to describe the variability of the data) coincide with the dimensionality of the space in which the data reside, and coincide with the width of the network. This assumption allows us to visually demonstrate the effect of the ``brush'', the mechanical analogy described above. Figure~\ref{fig:depth_increase} shows the path traversed by each point inside the null space induced by each layer of the network.

\paragraph{Increasing width.} Adding neurons in a single layer increases the number of cells and, crucially, allows the network to route null spaces outside the data's original dimensions. The count itself is classical: $h$ hyperplanes in general position in $\mathbb{R}^n$ cut the space into $\sum_{k=0}^{n}\binom{h}{k}$ regions~\citep{Zaslavsky1975}, which is the bound the linear-region analyses of ReLU networks build on~\citep{Montufar2014}. The rank of the layer fixes that count: the hyperplanes are invariant along the kernel, so the arrangement lives in the $r$-dimensional row space and produces at most $\sum_{k=0}^{r}\binom{h}{k}$ cells, with $r = \operatorname{rank} W$. A random wide layer is itself a random projection, and random projections preserve the geometry of an $n$-dimensional manifold at a target dimension that scales with $n$ and the target distortion, with the ambient dimension entering only logarithmically~\citep{BaraniukWakin2007}. That is a statement about geometry, not about how many classes a layer can separate. This creates null spaces that are not continuous in the input space. In the extreme case of a very wide but shallow network, the model can assign a distinct direction to each data point; the final projection layer can then gather points of the same class without affecting others - a manifestation of the well‑known capacity of wide networks to memorize finite samples.

\paragraph{Skip connections.} Skip connections modify the depth effect by adding the input (or previous block's output) to each block's output. In locally linear terms, this reduces the kernel because an identity component is added. Their primary role is to preserve directions that should not fall into the kernel, thus facilitating training of deep networks.

\section{Training and the Data Manifold}
\label{sec:training_manifold}

Given training data $(X, y)$, with $X\in \mathbb{R}^{n \times d_{\text{in}}}$, $y \in \mathbb{R}^n$, and $\mathcal{L}$ is a loss function, consider the null space of $\mathcal{L}\circ f(\cdot, \theta)$. Clearly, the newly obtained null space is the union of the null spaces of the model and the null space of the loss function.

\begin{figure*}[h]
    \centering
\includegraphics[width=\linewidth]{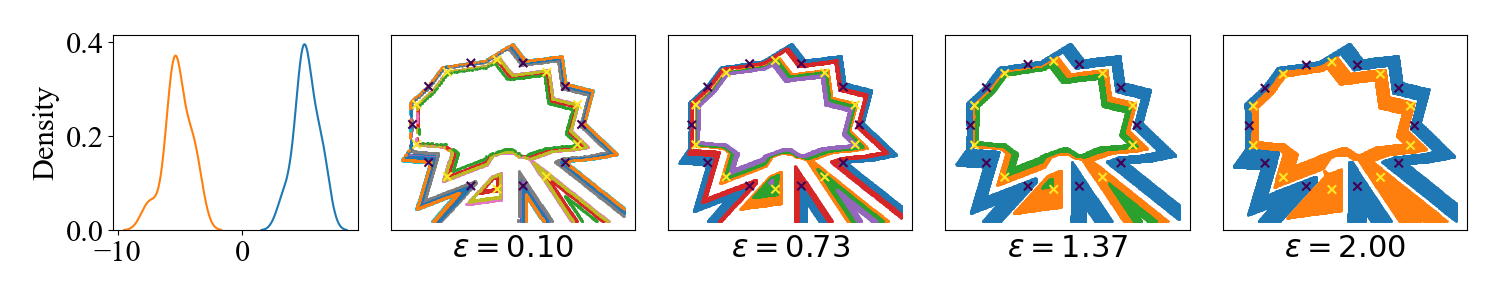} \\
\includegraphics[width=\linewidth]{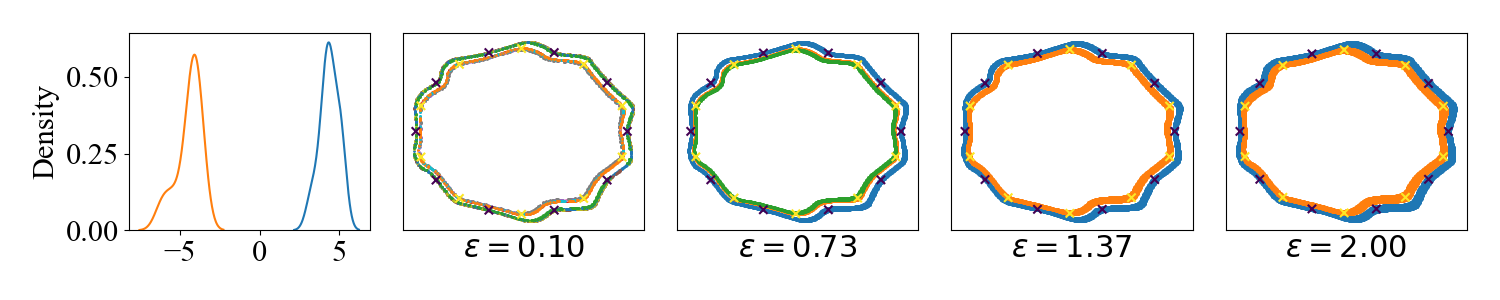}
    \caption{$\varepsilon$-tubes after the loss function for a trained network: for a network with ReLU (Top row) and for a network with ELU (Bottom row). The distribution of the model prediction over classes, taking into account the null space of the loss function (left column). Cross-entropy was used for training, so the value $\mathbf{1}^T f(x)$ is used for visualization. The remaining images show the $\varepsilon$-tubes of the training data for various values of $\varepsilon$.}
    \label{fig:model_var_epsilon_tubes}
\end{figure*}

Assume the data lie near a smooth compact $r$-dimensional manifold $M \subset \mathbb{R}^{d_\text{in}}$, where $r \ll d_\text{in}$---a standard assumption in machine learning~\citep{Lee2013Smooth}. Consider the cross-entropy $\mathcal{L}_{\text{CE}}$ as the loss function. The goal of training is to find the parameter values $\theta = \arg\min_\theta \sum_i \mathcal{L}_{\text{CE}}\left(f(X_i, \theta), y_i\right)$. The minimal value of the loss function is achieved when $\operatorname{SoftMax}(f(x)) = \mathbf{e}_l$ at all $x$, where $l$ is the label of the correct class and $\mathbf{e}_l$ is the one-hot vector with $1$ in the $l$-th cell. Consequently, for some $\varepsilon$, the $\varepsilon$-tube $\mathcal{N}_\varepsilon(\operatorname{SoftMax}(f(x)), \mathbf{e}_l)$ contains all objects of class $l$ (Figure~\ref{fig:model_var_epsilon_tubes}).
For a well-trained network, these $\varepsilon$-tubes constructed for different classes do not intersect. 

From this observation we formulate the \emph{training hypothesis}: minimizing empirical risk may steer the network to route null spaces along the support of each class distribution. A change orthogonal to the null space (i.e., in the complement of the kernel) directly affects the output and hence the loss. To become robust to within‑class perturbations while separating classes, the network could ``hide'' most intra‑class variation in the null space. Consequently, the data manifold becomes covered by such tubes, on which the output is constant. This is a hypothesis about training, not a consequence of the cell-wise structure, and the controls in Section~\ref{sec:experiments} bear it out only in part.

\begin{figure}[h]
    \centering

    \includegraphics[width=\linewidth]{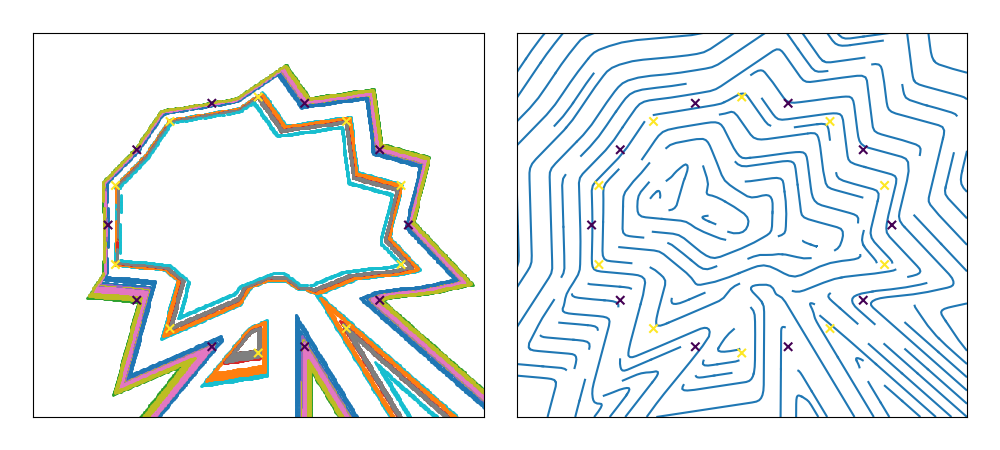}
    \caption{(a) $\varepsilon$-tubes after the loss function for a trained network, for a small value of $\varepsilon$. (b) Visualization of the null space as a vector field at each point of the input space.}
\end{figure}

\begin{figure}[h]
    \centering
    \includegraphics[width=0.49\linewidth]{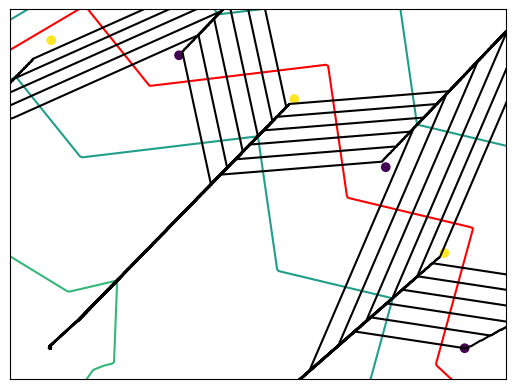}
    \includegraphics[width=0.49\linewidth]{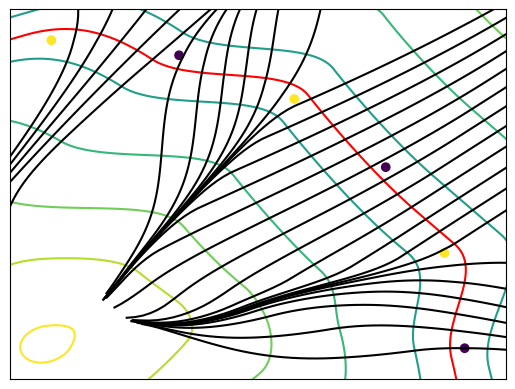}
    \caption{Local basis for a network with ReLU (left) and with ELU (right). Colored lines represent the level lines of ``signal preservation'' (the null spaces). The red line is the null space of zero, which corresponds to the decision boundary. Black lines are tangent lines to the local basis defined by the Jacobian matrix at each point. The pair of the null space and the local basis defines a local trivial bundle of the input space \(\mathbb{R}^{d_{\mathrm{in}}}\). During training, the neural network forms a corresponding coordinate grid of ``preservation-removal'' of the signal.}
    \label{fig:local_basis}
\end{figure}

Additionally, besides the signal that the network ``hides,'' there is also a ``preserved'' signal. To describe the corresponding information, we utilize the previously established fact that the local kernel of the Jacobian matrix coincides with the tangent space to the null manifold, meaning that the row space of the Jacobian defines the complementary directions of the “preserved signal” (Figure~\ref{fig:local_basis}). We refer to these directions as the \emph{local basis}. Consequently, to describe a neural network, it is sufficient to characterize its null space and its local basis. This pair also defines a local trivial bundle in \(\mathbb{R}^{d_{\mathrm{in}}}\). 
This preserved--suppressed decomposition is precisely the predictive--invariant duality discussed above.

Read through this decomposition, training couples three objectives that are not reducible to one another: capturing the topology of the data manifold, reducing its dimension, which always costs something, and choosing where that loss falls. The cell-wise kernel describes the second and third at a point, since it is the subspace actually discarded there, while the loss and the architecture decide which directions it contains. The first is invisible to the local description, because every cell is affine. A local estimate of the rank of the manifold and a global one therefore need not agree, and the gap between them is a natural candidate for how much dimension was spent on global rather than on local resolution; we leave its quantification open here.


Although the theoretical justification is presented for ReLU networks, the mathematical framework of \(\varepsilon\)-tubes, used to analyze the preserved and removed signals, generalizes to a broader class of models. As an example, in this work, we consider architectures based on ELU. The visualization of the local basis (Figure~\ref{fig:local_basis}) shows that the ELU function does not lead to a complete collapse of variability into its null subspace, which is characteristic of ReLU networks. Nevertheless, it provides significant local compression of the space, as indicated by the high density of local basis lines (black lines) in the corresponding region of the image. In contrast, the use of ReLU leads to the overlapping of these curves, forming regions of infinite density.

\section{Experimental Validation}
\label{sec:experiments}
In this section we empirically test the effects described in the theoretical part.
More precisely: \textbf{(1)} the rank of the input–output Jacobian $J_f(x)$ decreases over
training, enlarging the null space; \textbf{(2)} we next verify 
 that any small displacement of the input
$\Delta x \in \ker J_f(x)$ leaves the output of the model invariant to first order (\S~\ref{subsec:formalizing_null_space}),
i.e.\ perturbation directions that lie closer to the local null subspace leave the
output comparatively unchanged; and \textbf{(3)} since the model's null space grows with
depth (\S~\ref{sec:neural_null_space}), planting a new class along directions in the
null space should require more training steps for deeper models. For brevity, technical details and extended results are moved to the appendix. Readers interested in a more thorough presentation of the experiments and  results may skip directly to Appendix~\ref{app:extra_results}.

\paragraph{(1) Jacobian rank contraction over training.} We measure the input-dependent rank of $J_f(x)$ over training steps for both synthetic and real datasets. Figure~\ref{fig:rank-combined} shows that the rank decreases with training.
On the synthetic $\mathbb{R}^6$ input data, the rank reaches exactly two,
matching the two label-bearing coordinates by construction. Equivalently,
the remaining four input dimensions form the invariant component,
mirroring the predictive--invariant dimensional duality above.
For real data the rank decreases as well, but the extent of the decrease depends on the model–dataset combination; we also observe a rebound in rank on the harder tasks (CIFAR-10) as training continues. Overall, these results demonstrate null-space growth on both real and synthetic data. 


\begin{figure}[h]
    \centering
    \begin{subfigure}{0.48\linewidth}
     \centering
        \includegraphics[width=\linewidth]{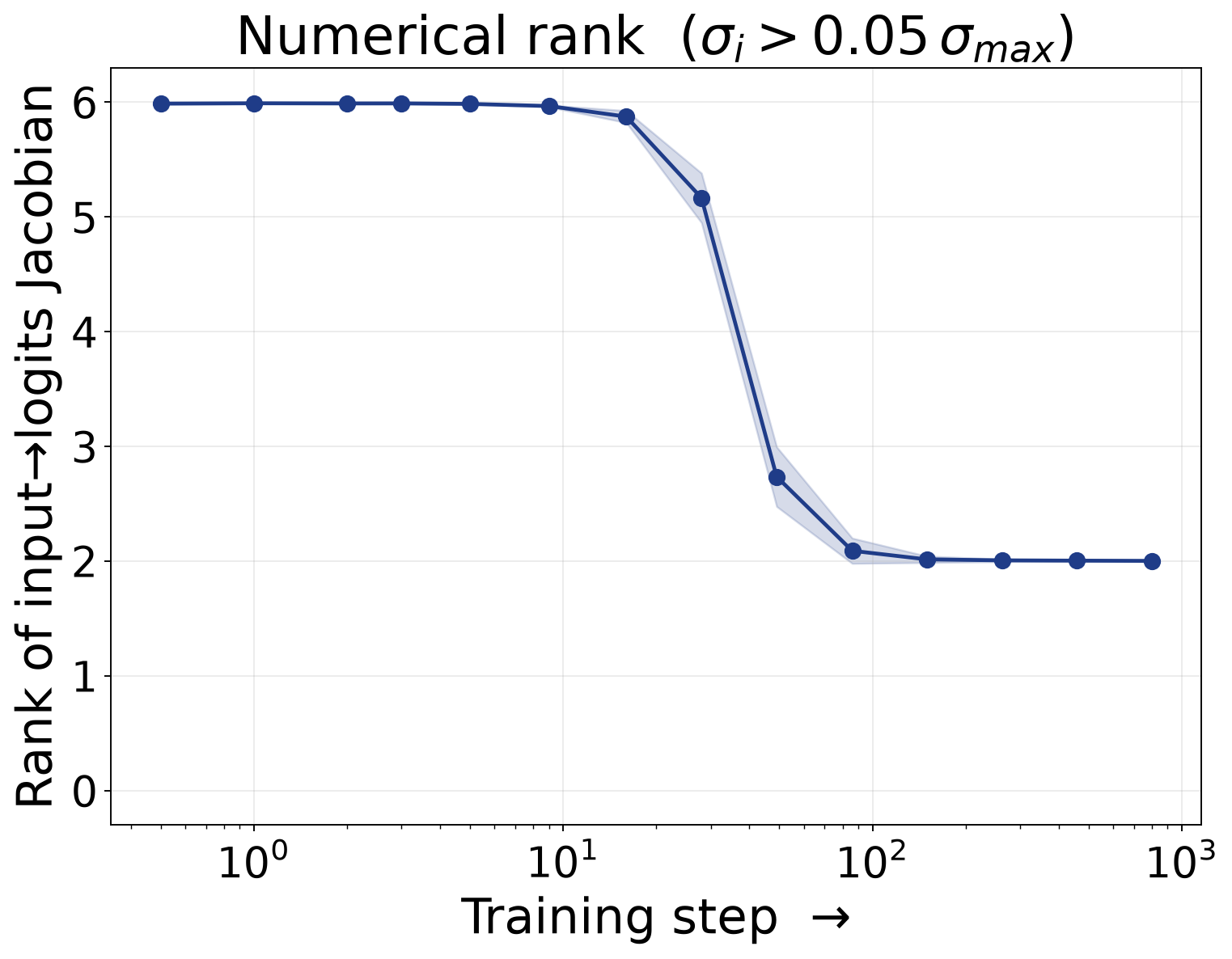}
        \caption{Synthetic codebook experiment, plotted against training step.}
        \label{fig:synth-thresh-rank}
    \end{subfigure}
    \hfill
    \begin{subfigure}{0.48\linewidth}
    \centering
        \includegraphics[width=\linewidth]{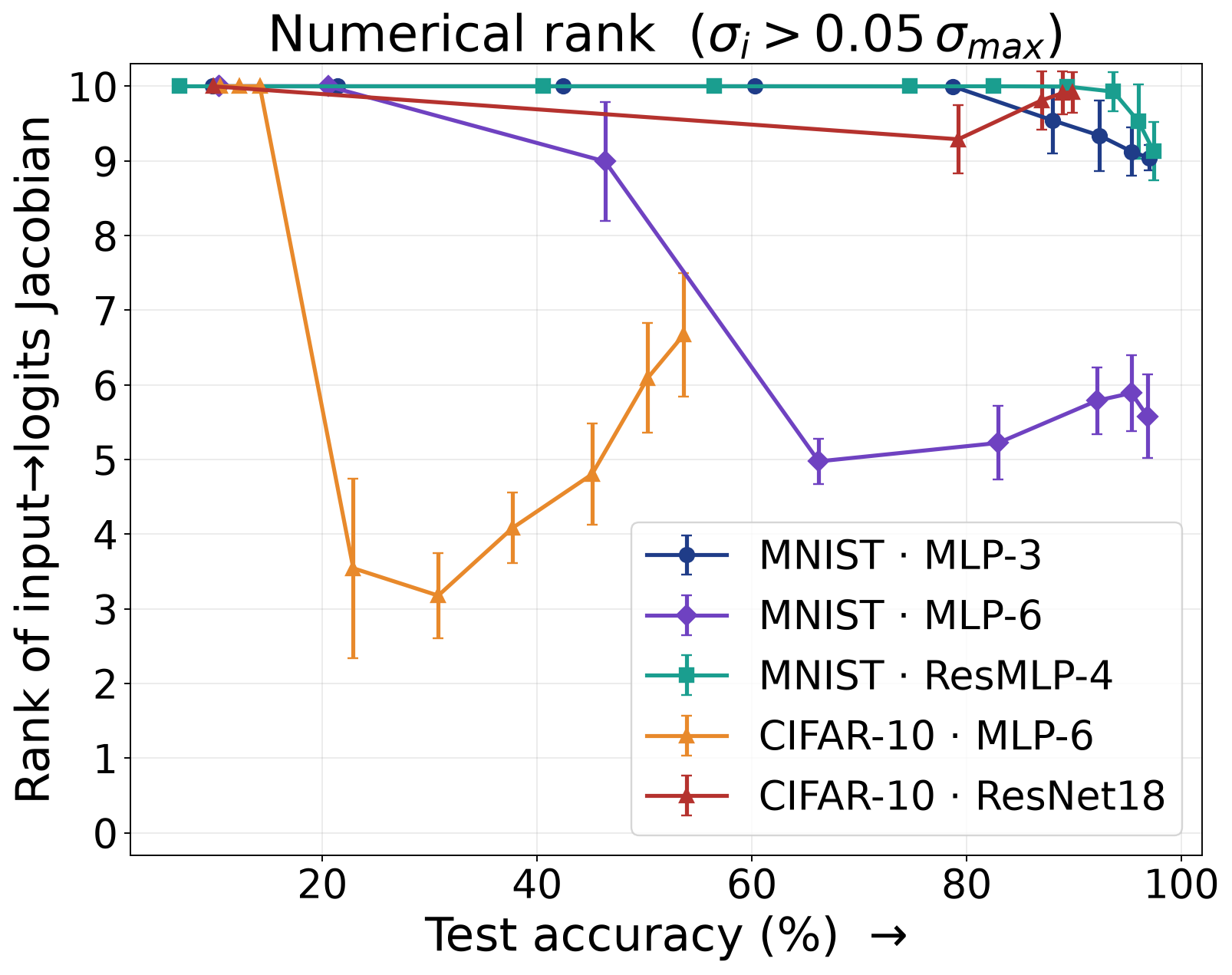}
        \caption{MNIST and CIFAR-10, five model/dataset pairs, plotted against test accuracy.}
        \label{fig:thresh-rank-real}
    \end{subfigure}
  \caption{Rank with threshold cut-off of the input$\to$output Jacobian. (a) On the synthetic data, the rank falls monotonically from full rank $6$ to $2$ - exactly the number of label-bearing coordinates. (b) The same contraction appears across five MNIST/CIFAR-10 model/dataset pairs, plotted against test accuracy. MLP-6 contracts most sharply, while models with residual - ResNet18 and ResMLP-4 resist longest.}
    \label{fig:thresh-rank-combined}
\end{figure}

\paragraph{(2) Small displacement of the input.}
\begin{wraptable}{r}{0.5\textwidth}
\vspace{-10pt}
\centering\small
\caption{Within-class vs.\ between-class sensitivity ratio $r=S_{\text{within}}/S_{\text{between}}$ at the final layer, init vs.\ final checkpoint. Test accuracy at that checkpoint is given in parentheses.}
\label{tab:sensitivity-ratio}
\begin{tabular}{l c c}
\toprule
Model & Init.\ $r$ (acc.) & Final $r$ (acc.) \\
\midrule
 \textperiodcentered\ MLP-3 & 1.025 (9.7\%) & \textbf{0.798} (97.1\%) \\
 \textperiodcentered\ MLP-6 & 1.017 (10.3\%) & \textbf{0.861} (96.8\%) \\
 \textperiodcentered\ ResMLP-4 & 1.057 (6.7\%) & \textbf{0.838} (97.4\%) \\
\bottomrule
\end{tabular}
\vspace{-8pt}
\end{wraptable} Here we test whether representations change more when a point is moved toward a same-class neighbor than when it is moved toward a different-class neighbor. If a small step within the same class leaves the representation unchanged, that step direction lies in (or near) the network's local null space.

\begin{figure}[ht]
    \centering
    \includegraphics[width=0.7\linewidth]{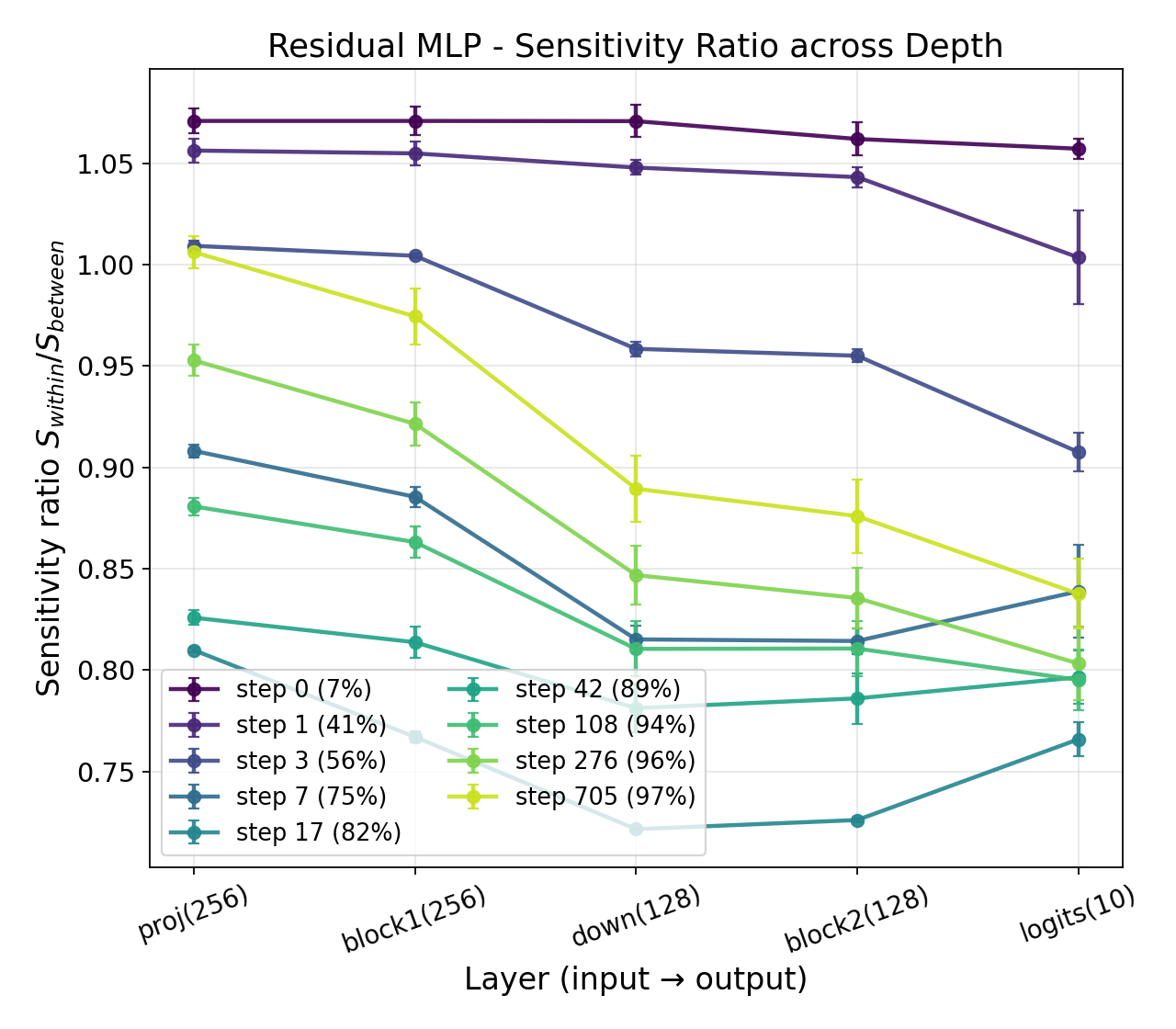}
    \caption{\textbf{Within-class invariance increases with depth.}
    Sensitivity ratio $S_{\mathrm{within}}/S_{\mathrm{between}}$ at each  layer, one line
    per checkpoint (dark - initialization and light - final). The initial profile is flat near
    $1.0$. Trained checkpoints decrease with depth, as within class invariance increases. 
    Error bars are the standard deviation across three runs.}
    \label{fig:depth}
\end{figure}

To evaluate this we use the MNIST test set and three pretrained models. We take 500 anchor samples, shift each a little toward same-class neighbors and measure $S_{\text{within}}$ as the $\ell_2$ distance between layer activations of the original and perturbed inputs. We then shift the same anchor toward different-class neighbors and measure $S_{\text{between}}$ the same way. We evaluate $r=S_{\text{within}}/S_{\text{between}}$ for each anchor and report the average score. Results for the final layer are presented in Table~\ref{tab:sensitivity-ratio}, and per-layer results are presented in Figure~\ref{fig:depth}. The mean ratio $S_{\text{within}}/S_{\text{between}}$ decreases both with depth and over the course of training because part of the within-class variation is displaced into the null space and $S_{\text{within}}(x)$ shrinks relative to $S_{\text{between}}(x)$ so the mean ratio falls below $1$. It is not absorbed as a whole: at the final layer the ratio reaches 0.80–0.86, and a same-class step still moves the representation $1.33$ times as much as an isotropic random step of the same length, against $1.70$ for a different-class step, so between-class steps remain the most disruptive.

\begin{figure}[ht]
    \centering
    \includegraphics[width=\linewidth]{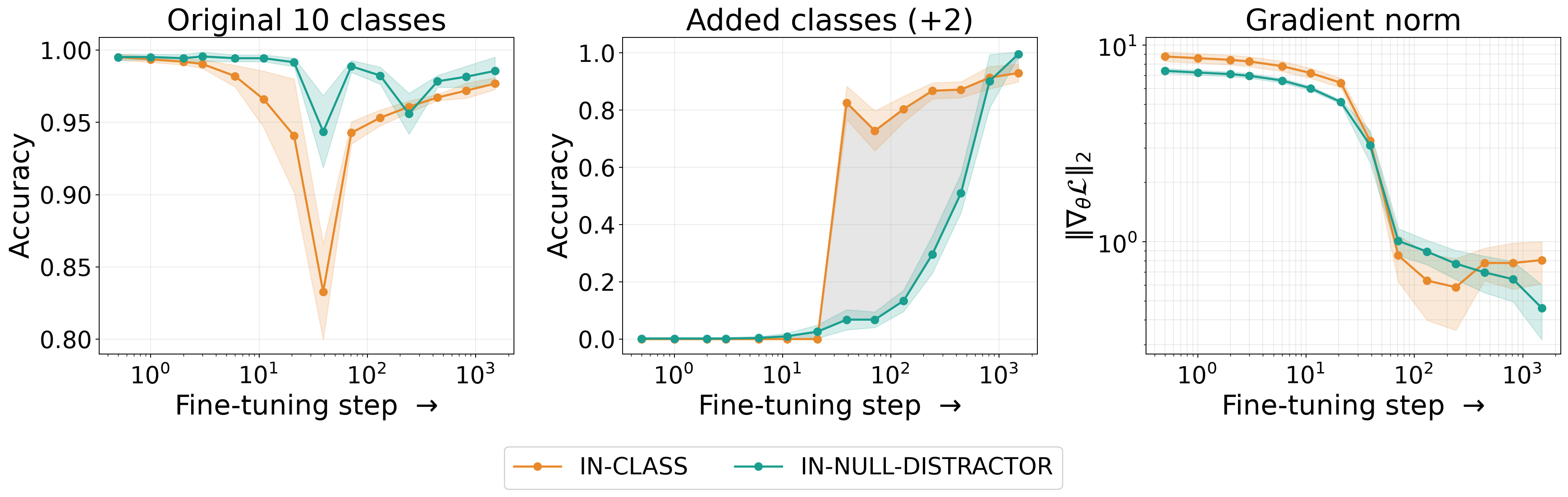}
    \caption{Continual learning with extra classes added. We measure (1) original ten classes accuracy, (2) accuracy for new classes only and  (3) gradient norms. Results are averaged over over five seeds.}
    \label{fig:null-accuracy}
\end{figure}

\paragraph{(3) Null Space and continual learning with new classes.}
\begin{wraptable}{r}{0.5\textwidth}
\centering\small
\caption{Accuracy gap between IN-CLASS and IN-NULL added class(es) from Equation~\ref{eq:time_avg_gap} by model depth and activation function.}
\label{tab:gap-depth-activation}
\begin{tabular}{l l c c c }
\toprule
Depth & Act.\ & $c{+}1$ & $c{+}2$ & $c{+}3$  \\
\midrule
3 & ELU & 0.142 & 0.192 & 0.190  \\
5 & ELU & 0.235 & 0.310 & 0.308  \\
7 & ELU & 0.287 & 0.355 & 0.395  \\
9 & ELU & 0.327 & 0.405 & 0.416  \\
\midrule
3 & ReLU & 0.169 & 0.225 & 0.250  \\
5 & ReLU & 0.268 & 0.318 & 0.308  \\
7 & ReLU & 0.337 & 0.366 & 0.383  \\
9 & ReLU & 0.358 & 0.279 & 0.257  \\
\bottomrule
\end{tabular}
\end{wraptable} Consider a model that has already been trained, and suppose a new class is added to it. If the direction defining the new class already lies in the model's null space, we expect learning on that class to converge more slowly. To test this hypothesis we train a simple MLP on a small synthetic dataset constructed as follows. We use two fixed, disjoint pools of vectors in $\mathbb{R}^2$: a $10$-vector \textit{class pool} and a $16$-vector \textit{distractor pool}. Every input to the model is $[x_{2d},\text{dist}_a,\text{dist}_b]\in\mathbb{R}^6$, where $\text{dist}_a$ and $\text{dist}_b$ are drawn independently and uniformly from the initial pool. Each vector of the class pool is perturbed by $\varepsilon\sim\mathcal{N}(0,0.07^2I)$ and during initial model training only $x_{2d}$ carries the label while $\text{dist}_a$ and $\text{dist}_b$ are pure distractors. Once the model is trained to predict  ten initial classes, we add new classes in one of two ways. First by extending the class pool $x_{2d}$ with new prototypes, or second by assigning a new class to a fixed pair $(\text{dist}_a,\text{dist}_b)$ from the distractor pool. In the latter scenario the input becomes $[\varepsilon,\text{dist}_a,\text{dist}_b]\in\mathbb{R}^6$, where $x_{2d}$ replaced with noise $\eta\sim\mathcal{N}(0,I)$, carrying no class information.

Results are presented in Figure~\ref{fig:null-accuracy} for fine-tuning phase when extra classes added. Accuracy of original classes is affected the most when new classes are added in $x_{2d}$ in-class dimensions - the first panel. The second panel demonstrates that when classes are placed in distractor- or null-space (in-null-class) the model converges slower which corresponds to lower gradient norms during training. We further evaluate how model depth affects in-null-class fine-tuning. As predicted by the theory, deeper models have a "bigger" null space and therefore require more iterations to incorporate new classes. Results are presented in Table~\ref{tab:gap-depth-activation}, where we summarize the accuracy gap between in-class and in-null added class(es) as an area between accuracy curves - gray area in Figure~\ref{fig:null-accuracy} computed according to Equation~\ref{eq:time_avg_gap}. Results demonstrate that this gap grows with the model depth.

\section{Conclusion}

In this work we have proposed a geometric formalism for describing the training process of deep neural networks through the structure of their null spaces. We generalized the classical notion of the kernel of a linear operator to the case of nonlinear mappings, defining the global null space as the preimage of a fixed output representation and the local null subspace as the kernel of the Jacobian matrix.

For ReLU networks, it was shown that inside each activation cell the network coincides with the affine mapping \(A_Jx+c_J\), so the local invariances are fully determined by the kernel \(\ker A_J\). In addition, it was established that the null subspaces of adjacent cells match one another: their intersection has codimension at most one relative to each of them. This makes it possible to regard the global null set of the model as a piecewise-affine gluing of local fragments.

Within the proposed interpretation, training would be the process of transferring intra-class data variations into the null spaces of the network while preserving inter-class differences. The controls in Section~\ref{sec:experiments} bear this out only in part: same-class displacements are suppressed relative to between-class ones, but they are not \emph{wholly} placed in the Jacobian kernel, and a ratio below one alone does not establish the mechanism. This yields a predictive--invariant geometric picture in which locally preserved directions are complementary to locally suppressed directions, connecting ReLU local linearity, local predictive feature learning, and intra-class representation collapse.

The proposed formalism also provides an interpretation of the influence of the model architecture. The depth of the network can be regarded as a mechanism for the sequential accumulation of local invariances and the enlargement of global null spaces, whereas the width increases the number of activation cells and expands the network's ability to construct complex invariance zones.

Open questions remain regarding a strict quantitative description of the growth of null spaces during training, the connection of their geometry with the generalization ability of the model, and the development of practical metrics for measuring the structure of \(\varepsilon\)-tubes in real neural networks. The proposed conceptual apparatus opens promising future directions. These include analyzing the redundancy of rotation matrices, deriving theoretical architectural bounds from random projection theory, exploring connection to weight and activation sparsity, designing novel regularizers for robust representation learning, predicting and interpretable constructing null spaces for better controllability, and studying the implications for the Lottery Ticket Hypothesis. We provide an extended discussion of these open questions and future research directions in Appendix~\ref{sec:future_directions}.



\subsection*{AI use statement}

Generative AI tools were used to assist with drafting and editing text, with writing and reviewing analysis code, and with mechanical consistency checks of the numbers and references against the stored experiment outputs. All AI-assisted output was verified against the code, the data and the formal development before inclusion. We take responsibility for the final content of this work, including text, claims or artifacts produced with the aid of generative AI.

\subsection*{Reproducibility statement}

The Lean formalization is included in the arXiv ancillary files at \texttt{anc/lean/}, together with a generated axiom report and the script that regenerates it. Appendix~\ref{app:technical} gives the experimental setup and Appendix~\ref{app:extra_results} the extended results. The experiment scripts and raw outputs are not included in this source archive.

\bibliography{references}
\bibliographystyle{arxiv_preprint}

\appendix
\clearpage
\section*{Appendix Contents}
\noindent
\makebox[0.8\linewidth][l]{\nameref{sec:extended_related_work}}\dotfill\pageref{sec:extended_related_work}\par
\makebox[0.8\linewidth][l]{\nameref{sec:proof_theorem_1}}\dotfill\pageref{sec:proof_theorem_1}\par
\makebox[0.8\linewidth][l]{\nameref{sec:smooth_trajectory}}\dotfill\pageref{sec:smooth_trajectory}\par
\makebox[0.8\linewidth][l]{\nameref{sec:future_directions}}\dotfill\pageref{sec:future_directions}\par
\makebox[0.8\linewidth][l]{\nameref{app:extra_results}}\dotfill\pageref{app:extra_results}\par
\hspace{1.5em}\makebox[0.75\linewidth][l]{\nameref{app:j_rank}}\dotfill\pageref{app:j_rank}\par
\hspace{1.5em}\makebox[0.75\linewidth][l]{\nameref{app:class_displacement}}\dotfill\pageref{app:class_displacement}\par
\hspace{1.5em}\makebox[0.75\linewidth][l]{\nameref{app:continual_learning}}\dotfill\pageref{app:continual_learning}\par
\makebox[0.8\linewidth][l]{\nameref{app:technical}}\dotfill\pageref{app:technical}\par
\hspace{1.5em}\makebox[0.75\linewidth][l]{\nameref{sec:toy_details}}\dotfill\pageref{sec:toy_details}\par
\hspace{1.5em}\makebox[0.75\linewidth][l]{\nameref{sec:synth-setup}}\dotfill\pageref{sec:synth-setup}\par
\hspace{1.5em}\makebox[0.75\linewidth][l]{\nameref{app:real_train}}\dotfill\pageref{app:real_train}\par
\makebox[0.8\linewidth][l]{\nameref{sec:formal}}\dotfill\pageref{sec:formal}\par
\bigskip

\section{Extended Related Work}
\label{sec:extended_related_work}

\textbf{Local Linearity and the Cellular Structure of ReLU Networks.}
It is known that a deep ReLU network partitions the input space into convex polytopes---\emph{cells}, inside which the function is affine~\citep{Montufar2014, Raghu2017}. In trained networks the number of such cells is considerably below the theoretical upper bound~\citep{Hanin2019}. Studies of the preimages of piecewise-linear mappings~\citep{Zhang2024} show that these preimages form polyhedral complexes whose properties are determined by the local linear transformation.

\textbf{Null Subspaces as a Mechanism of Invariance.}
The iterative null-space projection method (INLP)~\citep{Ravfogel2020} demonstrates that projecting onto the kernel of a linear classifier can remove undesirable information from the hidden representations. However, this approach is limited to a single linear layer. The related concept of a ``central subspace''~\citep{Adragni2009} addresses the same question for regression. Nevertheless, a general picture describing how the kernels are stitched together across cells has not yet emerged.

\textbf{Directional stability of the prediction.}
A complementary line measures how far a point can move in a direction before the predicted label changes. \citet{Salman2020} quantify this directional interval, and \citet{Islam2026NeuralExpansion} show that it grows during training, most strongly along directions whose Jacobian singular values are small, and use it to account for test accuracy, memorization and adversarial robustness. Their object is a bound on a region of \emph{label} invariance. The present work describes the exact structure of the \emph{value} invariance set: inside a cell $\ker J_f(x)=\ker A_J$ identically, so the level set is a coset of that kernel, and across a boundary two kernels agree to codimension one. That is a statement about how the invariance set is assembled, not about how large it is. The two objects are related: if $\|f(x)-y_0\|<\varepsilon$ and $2\varepsilon$ is below the margin at $x_0$, the class at $x$ is still that of $x_0$, so the value-invariance tube is contained in the label-invariance region. Our structure makes exact, cell by cell, what their bounds quantify on average along a ray.

\textbf{Neural Collapse and the Collapse of Intra-Class Variability.}
The neural collapse phenomenon~\citep{Papyan2020} refers to the contraction of intra-class variation to zero at the final stage of training. Further studies~\citep{Tirer2022, Parker2023HiddenLayers} observed collapse in the intermediate layers as well. In~Related analyses~\citep{Han2022} study when such a collapsed configuration is optimal. The cascading nature of collapse through hidden layers~\citep{Parker2023HiddenLayers} is consistent with the idea of layer-by-layer ``hiding'' of variation in the null space, although an explicit connection between neural collapse and local affine mappings has not previously been established.

\textbf{Dimensional Collapse and Rank Control in SSL.}
Within self-supervised learning methods, the problem of dimensional collapse is actively discussed: hidden representations lose informativeness because of an abnormally high kernel dimensionality. \citet{Jing2022} analyzes the mechanisms of collapse and proposes decorrelation methods are proposed to overcome it. In contrast, in supervised learning tasks, dimensional collapse within classes can be beneficial: the network preserves full rank for inter-class differences while placing intra-class variations into the null space. The alignment and uniformity requirements~\citep{Wang2020} and covariance-matrix regularizers (VICReg~\citealp{Bardes2022}, Barlow Twins~\citealp{Zbontar2021}) can be interpreted as ways of controlling kernel geometry.

\textbf{The Role of Architectural Parameters: Width, Depth, Skip Connections.}
Skip connections, used in residual architectures~\citep{He2016ResNet, He2016Identity}, alter the structure of null spaces: an identity mapping keeps the signal from being completely nullified, which is associated with a smoother loss landscape~\citep{Balduzzi2017} and with the disappearance of singularities~\citep{Orhan2020}. In our exposition, skip connections serve as a tool for controlling which directions remain in the image. The question of how width and depth affect the dimensionality and connectivity of null spaces has received little attention in the literature. We take initial steps in this direction by drawing on results about universal approximation in narrow networks~\citep{Kidger2020}.

\textbf{Proxy Metrics, MoCo, BYOL, and the Manifold of Centroids.}
Proxy-oriented methods~\citep{Kim2020} and the contrastive algorithms such as MoCo~\citep{He2020} and BYOL~\citep{Grill2020} can be described as forming a kernel for intra-proxy variations while keeping an orthogonal subspace for classification. The proposed formalism makes it possible to analyze these approaches from a unified standpoint.

\textbf{The Information Bottleneck Method and Training Dynamics.}
The Information Bottleneck method~\citep{Tishby2000} and its application to deep networks~\citep{ShwartzZiv2017} describe training as a compression of the input signal while retaining information about the output. Geometrically, compression corresponds to an increase in kernel dimensionality. Exact solutions for linear networks~\citep{Saxe2014} describe how the weight spectrum evolves during training, but they have not been extended to the piecewise-linear ReLU case.

\textbf{Other Directions: Gating, Random Projections, Uncertainty Estimation.}
Models with gated linear units (GLU)~\citep{Dauphin2017} can also be viewed as a means of locally selecting dimensions for the kernel and the image. Random projections~\citep{Achlioptas2003} preserve distances while discarding one direction; a trained network differs in that which directions are discarded follows the data rather than being drawn at random. This perspective offers fresh insight into weight sparsification~\citep{Louizos2018} and activation sparsity~\citep{Kurtz2020}. Finally, the idea of the distance to a cell boundary as a measure of sample typicality, used for outlier detection~\citep{Mickisch2020} and using the Mahalanobis distance~\citep{Lee2018}, is naturally connected in our formalism to the thickness of the $\varepsilon$-tubes.

\textbf{Local Predictive Representations and Neuron Specialization.}
\citet{Abedsoltan2026} show that MLP neurons can specialize to locally predictive
directions without forming a single global low-dimensional representation.
Their preserved directions are dual to our invariant ones: in the single-index
case, $\ker J_{h_c}(x)=u_c^\perp$ whenever $g_c'\neq0$. 

Thus, a number of important but disparate results have accumulated, each touching on separate aspects of the geometry of neural networks. The proposed concept of cell‑wise null spaces makes it possible to unify these results into a single formalism and to describe how network architecture affects the shape and connectivity of invariant directions.

\section{Proof of Theorem~\ref{thm:kernel_matching}}
\label{sec:proof_theorem_1}

For convenience, we repeat the formulation of Theorem~\ref{thm:kernel_matching} here:

\paragraph{Theorem~\ref{thm:kernel_matching} (Kernel matching for adjacent cells).}
\emph{Let the activation cells \(\Omega_J\) and \(\Omega_{J'}\) be adjacent, differing in exactly one neuron's activation. Then their local null subspaces \(\ker A_J\) and \(\ker A_{J'}\) intersect in a subspace of codimension at most \(1\) relative to each of them:
\[
\dim(\ker A_J\cap\ker A_{J'})
\ge
\max\left(\dim\ker A_J, \dim\ker A_{J'}\right)-1
\]
In other words, adjacent kernels differ by at most one direction.}

\begin{proof}
When a continuous trajectory crosses the common boundary of adjacent polytopes, 
exactly one $i$-th neuron in some hidden layer $l \in \{1, \dots, L-1\}$ 
changes its sign, turning the pre-activation to zero: $(W^{(l)} h^{(l-1)} + b^
{(l)})_i = 0$. For all layers \(k\neq l\) we have
\[
D_J^{(k)}=D_{J'}^{(k)},
\]
and for layer \(l\)
\[
D_J^{(l)}-D_{J'}^{(l)}
=
\pm e_i e_i^\top,
\]
where $e_i$ is the canonical basis vector of the corresponding dimension.

Using the explicit notation for the cell transformation operator~\eqref{eq:matrix_A_J}, we express the difference of the Jacobian matrices $A_J$ and $A_{J'}$ for adjacent polytopes:
\begin{equation}
A_J - A_{J'} = W^{(L)} D_J^{(L-1)} \cdots W^{(l+1)} \left( \pm e_i e_i^T \right) W^{(l)} \cdots D_J^{(1)} W^{(1)}.
\label{eq:rank_one_diff}
\end{equation}
This expression~\eqref{eq:rank_one_diff} is an outer product of vectors, hence the difference of the affine matrices is a linear operator of rank at most~1: $\operatorname{rank}(A_J - A_{J'}) \le 1$.

Denote the kernel of this difference by $V = \ker (A_J - A_{J'})$. By the rank--nullity theorem, the dimension of this subspace satisfies the estimate $\dim V \ge d_{\mathrm{in}} - 1$, that is, $V$ has codimension at most $1$ in the space $\mathbb{R}^{d_{\mathrm{in}}}$.

Consider the structure of the intersection $\ker A_J \cap \ker A_{J'}$. For any 
vector $v \in \ker A_J$ (for which by definition $A_J v = \mathbf{0}$), the 
condition of belonging to the kernel of the adjacent cell $v \in \ker A_{J'}$ 
is equivalent to the equality $(A_J - A_{J'})v = \mathbf{0}$. Indeed, from the 
condition $A_J v = \mathbf{0}$ the chain of equivalences follows directly: $A_
{J'} v = \mathbf{0} \Longleftrightarrow A_J v - A_{J'} v = \mathbf{0} 
\Longleftrightarrow (A_J - A_{J'})v = \mathbf{0}$. Thus the set-theoretic 
identity holds:
\begin{equation}
\ker A_J \cap \ker A_{J'} = \ker A_J \cap V.
\label{eq:proof_intersection_identity}
\end{equation}

For arbitrary subspaces $U, V \subseteq \mathbb{R}^{d_{\mathrm{in}}}$ the 
classical geometric estimate of the dimension of their intersection holds: $\dim
(U \cap V) \ge \dim U + \dim V - d_{\mathrm{in}}$. Setting $U = \ker A_J$ and 
substituting the lower bound for $\dim V \ge d_{\mathrm{in}} - 1$, we obtain:
\begin{equation}
\dim(\ker A_J \cap V) \ge \dim\ker A_J + (d_{\mathrm{in}} - 1) - d_{\mathrm
{in}} = \dim\ker A_J - 1.
\end{equation}
Taking into account identity~\eqref{eq:proof_intersection_identity}, the first 
desired estimate follows immediately:
\begin{equation}
\dim(\ker A_J \cap \ker A_{J'}) \ge \dim\ker A_J - 1.
\end{equation}
By the symmetry of the problem, interchanging the roles of the indices $J$ and 
$J'$, we similarly obtain the inequality for the dimension $\dim\ker A_{J'}$. 
The theorem is fully proved.
\end{proof}

\section{Smooth Trajectory Analysis of Intra-Class Variations}
\label{sec:smooth_trajectory}

To analyze the geometry of local inter-class variations, it is convenient to represent the directions of intra-class variations as continuous paths connecting points of the same class within the null space. If two same‑class points are connected by a smooth trajectory $\gamma(t) \subset \mathcal{N}_{y_c}(f)$, then along it the value of the mapping is identically constant: $f(\gamma(t)) = y_c$. Differentiating this equality with respect to the parameter $t$ by the chain rule, we obtain:
\begin{equation}
J_f(\gamma(t)) \cdot \dot{\gamma}(t) = \mathbf{0},
\label{eq:chain_rule_null}
\end{equation}
from which it strictly follows that the tangent velocity vector of the trajectory at any moment belongs to the local kernel of the Jacobian:
\begin{equation}
\dot{\gamma}(t) \in \ker J_f(\gamma(t)).
\label{eq:tangent_inclusion}
\end{equation}
Thus intra‑class data variations correspond to directions that locally lie in the tangent null subspaces of the network. This representation allows us to relate the global structure of the null space to the local properties of the Jacobian, showing that intra-class data variations correspond to directions that locally lie in the tangent null subspaces of the network.

\section{Extended Discussion on Open Questions and Future Directions}
\label{sec:future_directions}

The presented conceptual apparatus opens a path to a deeper understanding of the internal geometry of deep networks and may form the basis for new methods of regularization, data augmentation, and uncertainty estimation. Here we outline several promising further research directions:
\begin{itemize}
    \item \textbf{Redundancy of Rotation Matrices.} Consider the network as a sequence of blocks constructing the null space and blocks performing rotation~\eqref{eq:model_into_WD}. WeightWatcher shows that LLM weight matrices statistically resemble random matrices. Since rotations only alter data orientation without affecting predictions, subsequent layers may simply compensate for these changes, or the final layer corrects the alignment. This suggests that multiple rotations may be redundant, raising the question of whether a network could use only null-space blocks and a single final rotation matrix.

    \item \textbf{Theoretical Bounds on Architecture.} In random projection (RP) theory, the small-distortion lemma establishes thresholds relating reconstruction error to projection matrix size, which directly corresponds to the null-space dimensionality. These bounds can be used to estimate the minimal network width for self-supervised learning (SSL) tasks or autoencoders, where the model must learn the data manifold independently of class labels.

    \item \textbf{Weight and Activation Sparsity.} RP theory offers methods for constructing sparse projection matrices~\citep{Achlioptas2003}, which might be extended to sparse rotation matrices. Furthermore, we hypothesize that activation sparsity in LLM skip-connections stems from complex vector mixing, where extra dimensions bring vectors closer without collapsing the space between them. Higher sparsity intensifies this effect, potentially explaining high LLM sparsity.

    \item \textbf{Regularization and Input Quality.} The underlying principles can be used to design regularizers that encourage "hiding" variations within the null space. Additionally, the dimensionality of the null space at a given point may serve as a proxy for generalization: wider null spaces should correspond to better invariance and reduced overfitting.

    \item \textbf{Training and Adaptive Network Construction.} Grounded in the concept of a "null space along class objects," we can predictably construct null spaces to improve network controllability and interpretability. Because gradients cannot lie along the null space, standard optimization methods inherently control the null space via the remaining signal; understanding this can yield more adaptive training methods.

    \item \textbf{Lottery Ticket Hypothesis.} The Lottery Ticket hypothesis states that over-parameterized networks contain sub-networks sufficient for training. This redundancy (large width) ensures that the initial random null space does not completely engulf the data signal. This suggests an alternative approach: initializing weights by explicitly accounting for the target null space and data distribution.
\end{itemize}

\section{Extended Results}
\label{app:extra_results}

This appendix empirically analyzes effects described by the theory: (1) that training contracts the rank of the input--output Jacobian, enlarging the null space; (2) that a trained network is less sensitive to input perturbations toward a same-class than to perturbations toward a different-class because same-class perturbations fall into the null space; and (3) that, because deeper networks accumulate larger null spaces, learning a new class which lies in the null space would take longer than learning one that does not. Full training and evaluation setups referenced throughout this appendix are given in Appendix~\ref{app:technical}.

\begin{figure}[ht]
    \centering
    \begin{subfigure}{0.95\linewidth}
        \includegraphics[width=\linewidth]{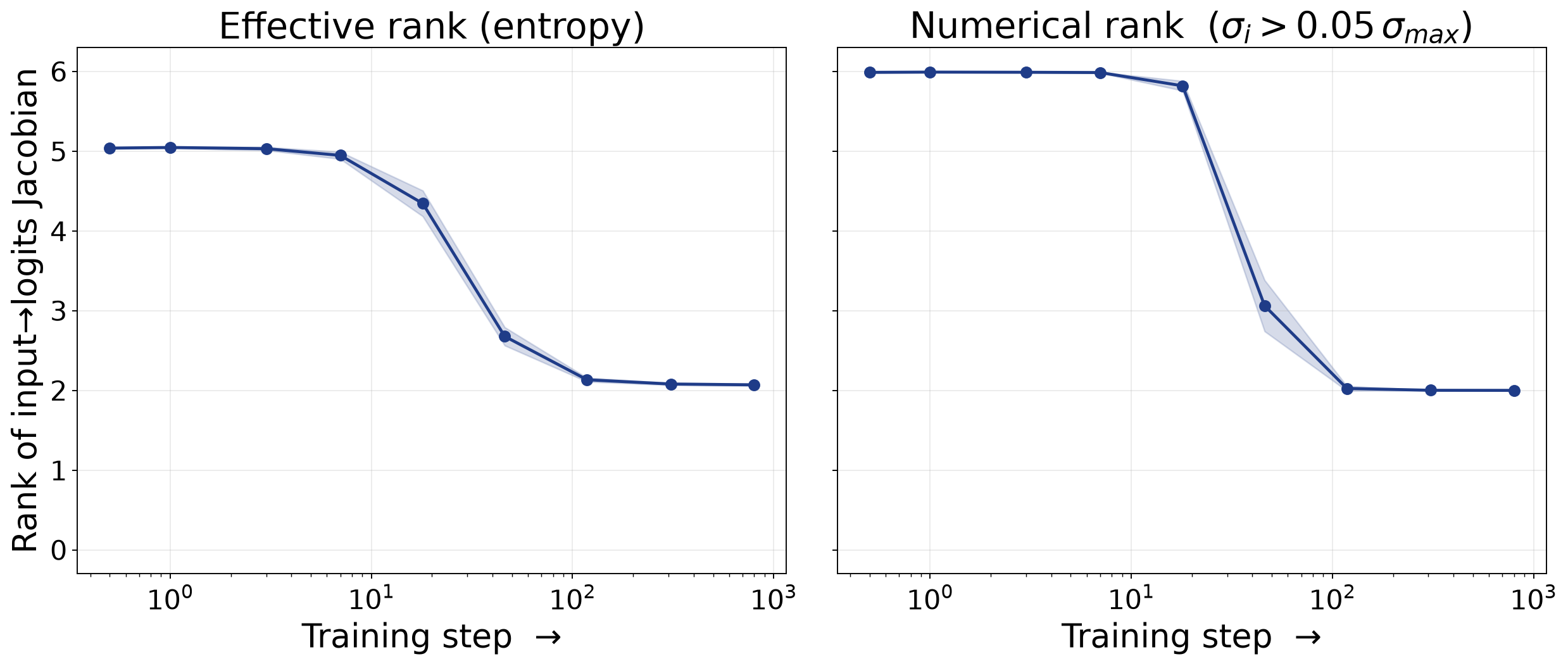}
        \caption{Synthetic codebook experiment for 10  classes. Initial training before new classes are added.}
        \label{fig:synth-rank}
    \end{subfigure}

    \begin{subfigure}{0.95\linewidth}
        \includegraphics[width=\linewidth]{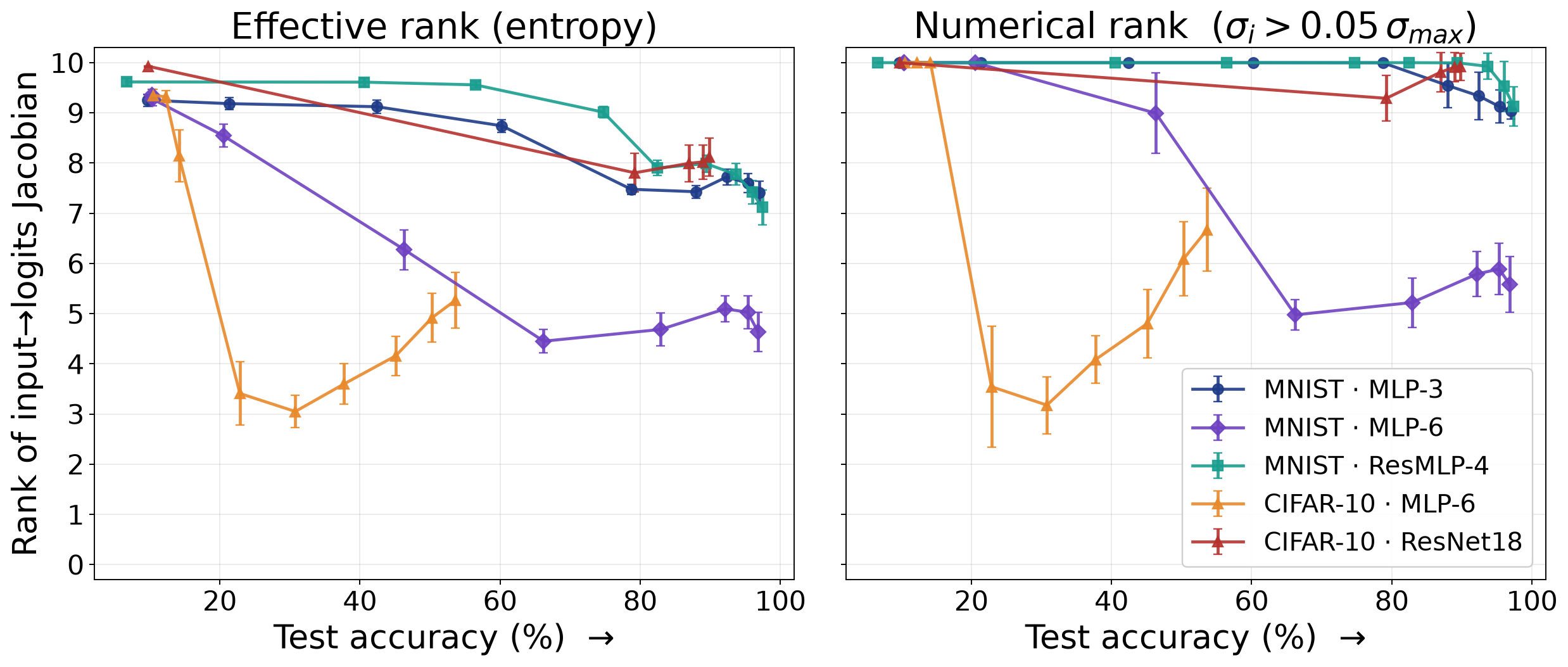}
        \caption{MNIST and CIFAR-10, five model/dataset pairs, plotted against test
        accuracy.}
        \label{fig:erank}
    \end{subfigure}

    \caption{Rank of the input$\to$output Jacobian,
    synthetic and real data. (a) On synthetic codebook task from \S~\ref{app:continual_learning}.
    Both the entropy-based effective rank and the numerical rank collapse from full rank $6$ to $2$ - 
    the number of label-bearing input coordinates by construction. (b) The same qualitative rank contraction appears across five
    real model/dataset pairs on MNIST and CIFAR-10. Since different models and datasets are presented, ranks are plotted against test
    accuracy as the only common shared axis.}
    \label{fig:rank-combined}
\end{figure}

\subsection{ (1) - Jacobian Rank Contraction over Training}
\label{app:j_rank}
For a ReLU network, the input-output Jacobian $J_f(x)\in\mathbb{R}^{d_{\mathrm{out}}\times d_{\mathrm{in}}}$ coincides, inside the activation cell containing $x$, with the fixed linear operator $A_J$ (Eq.~\eqref{eq:matrix_A_J}). The rank of $J_f(x)$ counts the input directions to which the output still responds, so a lower rank corresponds to a higher-dimensional null space $\ker A_J$. If training transfers intra-class variation into the null space, as the theory predicts, the rank of $J_f(x)$ should \emph{fall} as training progresses.

We test this across two settings: the synthetic codebook dataset described in \S~\ref{app:continual_learning} below and evaluated with MLPs of different depths, and five real MNIST/CIFAR-10 model/dataset pairs -- plain and residual MLPs, and a ResNet18. Full architecture, optimization, and data details are given in \S~\ref{sec:synth-setup} for synthetic-data setup and \S~\ref{app:real_train} for real-data setup.

\textbf{Metrics:} We report the numerical (threshold) rank -- the count of singular values above a small cutoff to avoid the impact of small noise components. We also use the entropy-based effective rank, which does not require any threshold $\operatorname{erank}(J_f)=\exp(-\sum_i p_i\log p_i)$, $p_i=\sigma_i/\sum_j\sigma_j$ over the singular values $\sigma_i$ of $J_f$.

\begin{figure}[ht]
    \centering
        \includegraphics[width=\linewidth]{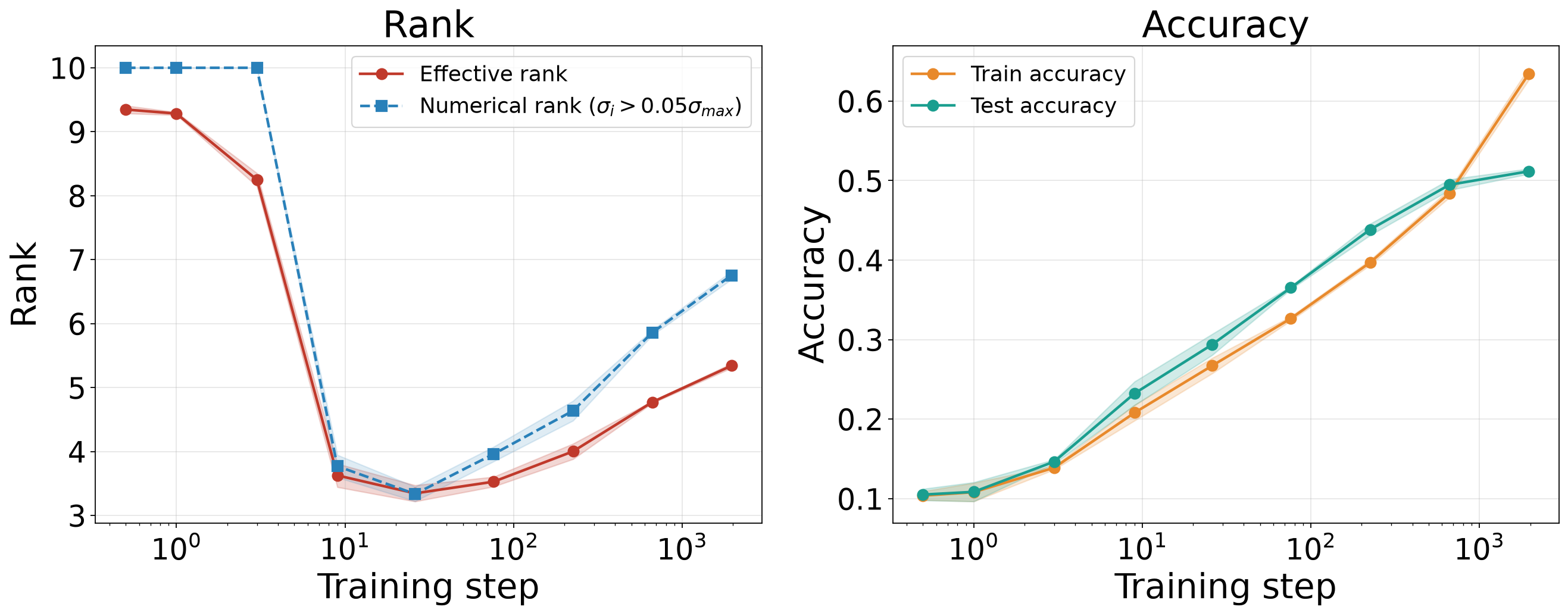}
        \caption{Rank and train/test accuracies for ResMLP-6 model. Rebound and model overfitting do not coincide.}
        \label{fig:overfit}
\end{figure}

Figure~\ref{fig:rank-combined} plots rank against training progress for two settings. \textbf{Panel (a)} shows the synthetic codebook experiment, where effective rank and numerical rank ($\sigma_i>0.05,\sigma_{\max}$) both fall monotonically from full  $6$ to $2$, where $2$ is exactly the number of label-bearing input coordinates by construction. \textbf{Panel (b)} plots rank against test accuracy across five MNIST/CIFAR-10 model/dataset pairs, and shows a slightly  different dynamic. Rank first \emph{falls}  then partially \emph{rebounds}. What differs is the depth and timing of the dip and the extent of the rebound, this dynamic is more explicit with effective rank.
This \textit{dip-then-rebound} effect is absent from the synthetic task in panel (a), which suggests a  harder feature-learning dynamic of real datasets. Early in training, while the loss is still nearly flat, the input$\to$logits Jacobian concentrates its spectrum onto a few task-aligned directions, collapsing the effective rank. Once the network begins to fit the data, it recruits the additional directions needed to separate the classes, and the effective rank climbs back toward the task's intrinsic dimension. We speculate that the dip's overall depth is set primarily by the dataset rather than the architecture. We further evaluated whether rank rebound is associated with model overfitting, as can be seen in Figure~\ref{fig:overfit}, rank rebound and discrepancy between test / train subsets occur at different iterations, therefore we cannot confirm this hypothesis. 


\subsection{ (2) - Within-Class vs.\ Between-Class Sensitivity}
\label{app:class_displacement}
The theory predicts that a well-trained network should be less sensitive to within-class than to between-class input perturbations of matched size: any perturbation direction lying in (or near) the local null subspace $\ker J_f(x)$ leaves the output unchanged to first order (Eq.~\eqref{eq:first_order_invariance}, \S~\ref{subsec:formalizing_null_space}), and the theory's central thesis is that training increasingly routes within-class variation into that subspace. 

We test this on the MNIST test set using three pretrained models -- a plain MLP-3, a plain MLP-6, and a residual MLP (ResMLP-4). The full training setup for all three is given in Appendix~\ref{app:real_train}. We sample 500 image anchors from that MNIST test set. Each anchor is shifted, by a single step of fixed size $\alpha=0.05$~\footnote{Each step is the unit vector $\frac{x_{\text{partner}}-x}{\lVert x_{\text{partner}}-x\rVert_2}$ scaled by $\alpha$, so every perturbation has the same magnitude regardless of how far the partner is.}, toward each of five same-class partners and five different-class partners in turn. At each layer $k$ we measure the $\ell_2$ distance between the $\ell_2$-normalized activations of the original and the perturbed input. Averaging this distance over the five partners of each type gives $S_{\text{within}}(x)$ and $S_{\text{between}}(x)$. The ratio $S_{\text{within}}(x)/S_{\text{between}}(x)$ is then averaged over all 500 anchors. Results are presented in Figure~\ref{fig:depth}, the mean ratio $S_{\text{within}}/S_{\text{between}}$ decreases both with depth and over the course of training, as within-class invariances $S_{\text{within}}(x)$ shrink relative to $S_{\text{between}}(x)$ and the mean ratio falls below $1$. All technical details are provided in Appendix~\ref{app:real_train}.

\textbf{Limitations of the experiment:} Reproducing the same experiment on the CIFAR-10 dataset did not result in the same within-class/between-class contrast. We explain it as CIFAR-10 images are far more diverse within a class, so moving from one image toward another same-class image is a large, unstructured displacement in pixel space — indistinguishable from noise — rather than a small, structured within-class interpolation.

\begin{figure}[h]
\centering
\begin{tikzpicture}[
  pool/.style={draw, rounded corners, minimum width=3.2cm, minimum height=3.2cm},
  classdot/.style={circle, fill=blue!70!black, inner sep=1.6pt},
  distdot/.style={circle, fill=orange!80!black, inner sep=1.2pt},
  arrow/.style={-{Latex[length=2.5mm]}, thick},
  box/.style={draw, minimum height=0.9cm, align=center, font=\small}
]

\node[pool] (classpool) at (0,0) {};
\node[above=0.05cm of classpool.north, align=center, font=\small]
  {\textbf{Class pool}\\$10$ prototypes $p_1,\dots,p_{10}\in\mathbb{R}^2$};
\foreach \i in {1,...,10} {
    \pgfmathsetmacro{\ang}{360/10*\i}
    \node[classdot] at ($(classpool)+(\ang:1.1cm)$) {};
}
\node[classdot, draw=red, line width=0.6pt] (psampled) at ($(classpool)+(36:1.1cm)$) {};

\node[pool] (distpool) at (6.5,0) {};
\node[above=0.05cm of distpool.north, align=center, font=\small]
  {\textbf{Distractor pool / IN-NULL classes}\\$16$ codes $\in\mathbb{R}^2$};
\foreach \i in {1,...,16} {
    \pgfmathsetmacro{\ang}{360/16*\i}
    \node[distdot] at ($(distpool)+(\ang:1.1cm)$) {};
}
\node[distdot, draw=red, line width=0.6pt] (da) at ($(distpool)+(45:1.1cm)$) {};
\node[distdot, draw=red, line width=0.6pt] (db) at ($(distpool)+(202.5:1.1cm)$) {};

\node[box, fill=blue!10] (x2d) at (0,-3.2)
  {$x_{2d}=p_c+\varepsilon$\\[1pt]$\varepsilon\sim\mathcal N(0,0.07^2 I)$};
\node[box, fill=orange!10] (dista) at (5.2,-3.2) {$\text{dist}_a$};
\node[box, fill=orange!10] (distb) at (7.8,-3.2) {$\text{dist}_b$};

\draw[arrow] (psampled) -- node[left,font=\scriptsize]{} (x2d.north);
\draw[arrow] (da) -- (dista.north);
\draw[arrow] (db) -- (distb.north);

\node[box, minimum width=2.4cm, fill=blue!10] (vx2d) at (2,-5.5)
  {$x_{2d}\in\mathbb{R}^2$\\ \scriptsize (signal)};
\node[box, minimum width=2.4cm, fill=orange!10, right=0cm of vx2d] (vdista)
  {$\text{dist}_a\in\mathbb{R}^2$\\ \scriptsize (nuisance)};
\node[box, minimum width=2.4cm, fill=orange!10, right=0cm of vdista] (vdistb)
  {$\text{dist}_b\in\mathbb{R}^2$\\ \scriptsize (nuisance)};
\node[draw, fit=(vx2d)(vdista)(vdistb), inner sep=0pt] (fullvec) {};
\node[below=0.15cm of fullvec] {$x=[x_{2d},\text{dist}_a,\text{dist}_b]\in\mathbb{R}^6$};

\draw[arrow] (x2d.south) -- ++(0,-0.4) -| (vx2d.north);
\draw[arrow] (dista.south) -- ++(0,-0.4) -| (vdista.north);
\draw[arrow] (distb.south) -- ++(0,-0.4) -| (vdistb.north);

\end{tikzpicture}
\caption{Construction of one codebook-dataset input. The class-bearing coordinate $x_{2d}$ is a noisy draw around one prototype from a fixed $10$-vector class pool. The two nuisance coordinates $\text{dist}_a,\text{dist}_b$ are independent draws from a disjoint, fixed $16$-vector distractor pool. Concatenating the three gives one $\mathbb{R}^6$ input.}
\label{fig:codebook-construction}
\end{figure}
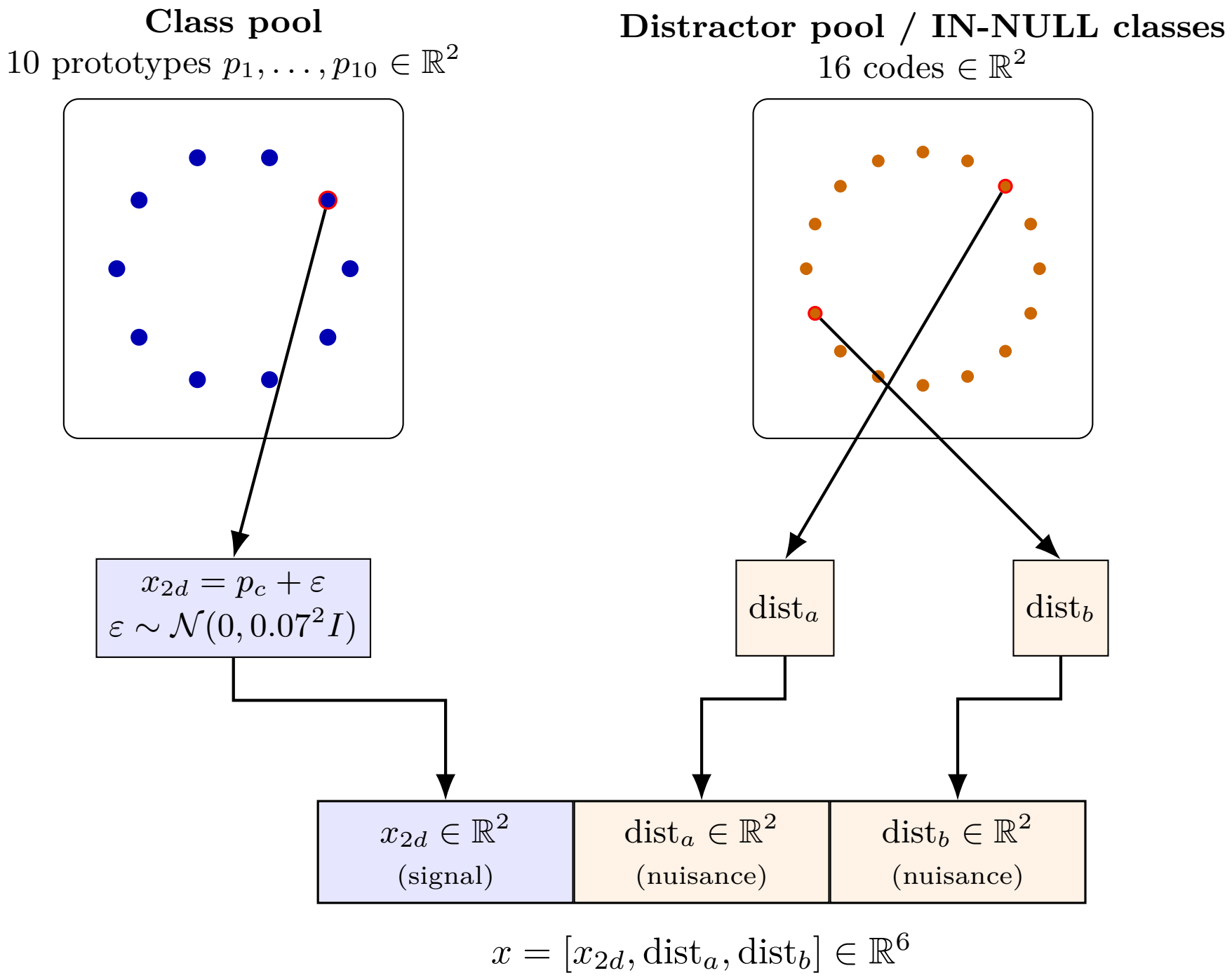

\subsection{(3) - Null Space and Continual Learning with New Classes}
\label{app:continual_learning}

If the direction defining a new class already lies within an already-trained model's null space, learning that class should converge more slowly than learning a class that does not. Moreover, since deeper networks accumulate larger null spaces (\S~\ref{sec:neural_null_space}), this slowdown should grow with depth. 

\paragraph{Codebook dataset.} We test two hypotheses above with a synthetic continual-learning task built on a \emph{codebook dataset}, which is constructed as follows. Every model input is $[x_{2d},\text{dist}_a,\text{dist}_b] \in \mathbb{R}^6$, where $x_{2d}\in\mathbb{R}^2$ carries the class label and $\text{dist}_a$ and $\text{dist}_b$ (both in $\mathbb{R}^2$) are drawn independently and uniformly from an initially fixed $\mathbb{R}^2$ $16$-vector \emph{distractor pool}, carrying no class information. A base classifier is first trained on ten classes, whose prototypes are drawn from another initially fixed $\mathbb{R}^2$ $10$-vector - \emph{class pool}. During training  each sampled prototype is perturbed by $\varepsilon\sim\mathcal{N}(0,0.07^2I)$ to produce  two class defining $x_{2d}$ coordinates, while $\text{dist}_a,\text{dist}_b$ act as pure nuisance distractors throughout base training. Both initial pools do not intersect. 
\paragraph{Continual learning with extended classes.}
The trained base classifier is then extended with $c\in\{1,2,3,4\}$ additional classes under two conditions:
\begin{itemize}
    \item \textbf{IN-CLASS} -- each new class is a fresh prototype added to the class pool. Two new $x_{2d}$ coordinates for each class, with $\text{dist}_a,\text{dist}_b$ still drawn as ordinary nuisance, exactly as for the base classes.
    \item \textbf{IN-NULL-CLASS} -- each new class is instead defined by a fixed pair $(\text{dist}_a,\text{dist}_b)$ drawn from the distractor pool, while $x_{2d}$ is replaced by pure noise $\eta\sim\mathcal{N}(0,I)$ carrying no class information. So recovering the class requires reactivating distractor directions that base training has already pushed into the null space.
\end{itemize}
Network width, optimizer, epochs, checkpoints, and seeds for this task are given in Appendix~\ref{sec:synth-setup}.
\begin{figure}[ht]
    \centering
    \includegraphics[width=\linewidth]{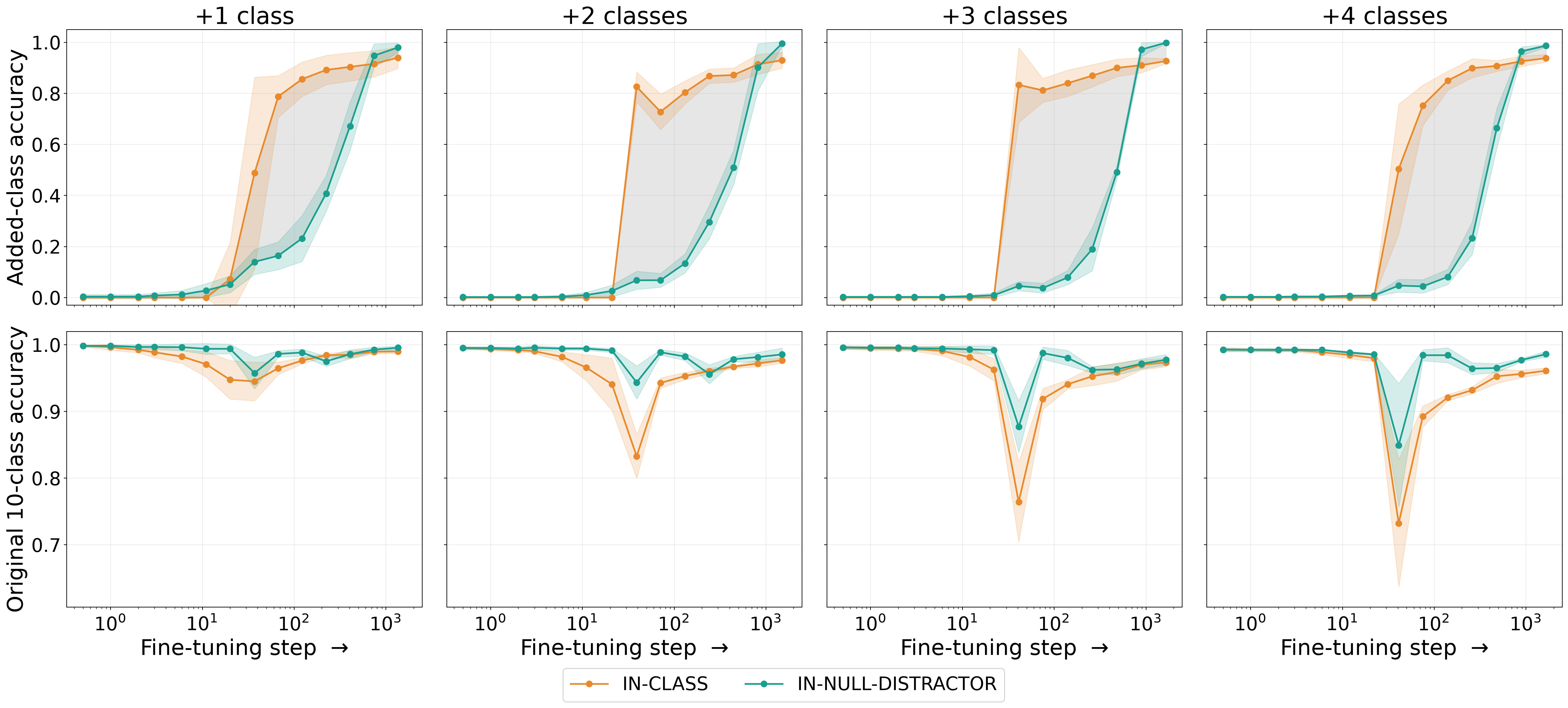}
    \caption{Original ten-class accuracy and added-class accuracy during fine-tuning, shown separately for each $c\in\{1,2,3,4\}$ and for both the IN-CLASS and IN-NULL class conditions. }
    \label{fig:null-accuracy-appendix-acc}
\end{figure}

\begin{figure}[ht]
    \centering
    \includegraphics[width=\linewidth]{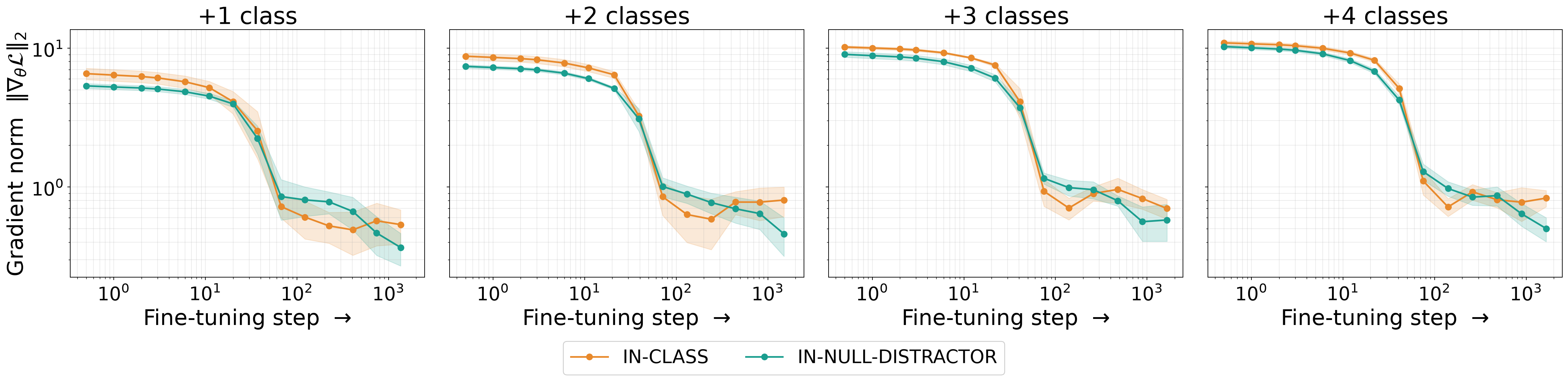}
    \caption{Gradient norm during fine-tuning, shown separately for each $c\in\{1,2,3,4\}$ and for both conditions.}
    \label{fig:null-accuracy-appendix-gradnorm}
\end{figure}
\paragraph{Slower convergence for inputs which fall into null-space.} Figure~\ref{fig:null-accuracy-appendix-acc} and Figure~\ref{fig:null-accuracy-appendix-gradnorm} show, for each $c \in\{1,2,3,4\}$ and both conditions, the original ten-class accuracy, the added-class accuracy, and the gradient norm over the course of fine-tuning. Across all four values of $c$, IN-NULL classes take substantially longer to reach a given accuracy threshold and are accompanied by lower gradient norms throughout fine-tuning, while IN-CLASS classes converge quickly but disturb the original ten-class accuracy more strongly. This is the full per-$c$ breakdown of the pooled summary shown in Figure~\ref{fig:null-accuracy} in the main text.

\paragraph{Continual learning is slower for IN-NULL classes for deeper models.} In the section above we established that new classes which inputs fall into null-space take longer to converge. Here we evaluate how this convergence depends on model depth.   We summarize the accuracy gap between IN-CLASS and IN-NULL added class(es)
as an area between accuracy curves -- the gray area in Figure~\ref{fig:null-accuracy-appendix-acc}. Let $\mathrm{acc}_{\text{IN-CLASS}}(t)$
and $\mathrm{acc}_{\text{IN-NULL}}(t)$ denote added-class accuracy at
fine-tuning step $t$, and let $T$ be the final checkpoint step. We define
\begin{equation}
    \bar\Delta \;=\; \frac{1}{\log_{10}T}\int_{0}^{\log_{10}T}
    \Big[\mathrm{acc}_{\text{IN-CLASS}}(t) - \mathrm{acc}_{\text{IN-NULL}}(t)\Big]\;
    d\log_{10}t,
    \label{eq:time_avg_gap}
\end{equation}
i.e.\ the mean accuracy gap over the run, weighted uniformly in $\log_{10}$-step
rather than in raw step count to match the log-spaced checkpoint schedule. We compute $\bar\Delta$ across network depths $\{3,5,7,9\}$ and two activation functions ReLU and ELU (architecture and optimization details are presented in Appendix~\ref{sec:synth-setup}). Table~\ref{tab:gap-depth-activation} in the main text summarizes $\bar\Delta$ by depth and activation function. Figures~\ref{fig:depth-elu} and~\ref{fig:depth-relu} below show the full underlying accuracy and gradient-norm curves.

\begin{table}[h]
\centering\small
\caption{Accuracy gap between IN-CLASS and IN-NULL added class(es) from Equation~\ref{eq:time_avg_gap} on the added class(es) $c$ with a fixed random $\mathbb{R}^6\!\to\!\mathbb{R}^4$ input projection.}
\label{tab:gap-projection}
\begin{tabular}{l c c c c}
\toprule
Depth & $c{+}1$ & $c{+}2$ & $c{+}3$ & $c{+}4$ \\
\midrule
5 & 0.053 & 0.172 & 0.146 & 0.107 \\
7  & 0.148 & 0.211 & 0.169 & 0.143 \\
9  & 0.279 & 0.218 & 0.190 & 0.166 \\
\bottomrule
\end{tabular}
\end{table}

\begin{figure}[ht]
    \centering
    \begin{subfigure}{0.85\linewidth}
        \includegraphics[width=\linewidth]{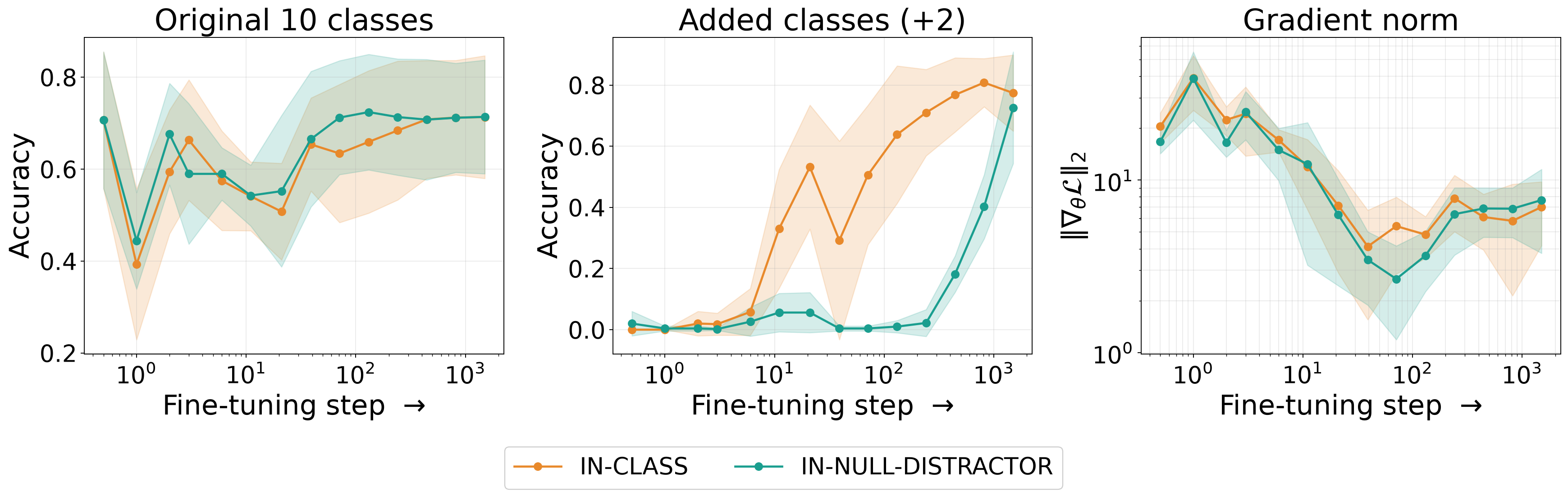}
        \caption{ReLU, depth 9, inputs projected $\mathbb{R}^6\!\to\!\mathbb{R}^6$}
        \label{fig:depth-relu-proj6to6-d9}
    \end{subfigure}
    \begin{subfigure}{0.85\linewidth}
        \includegraphics[width=\linewidth]{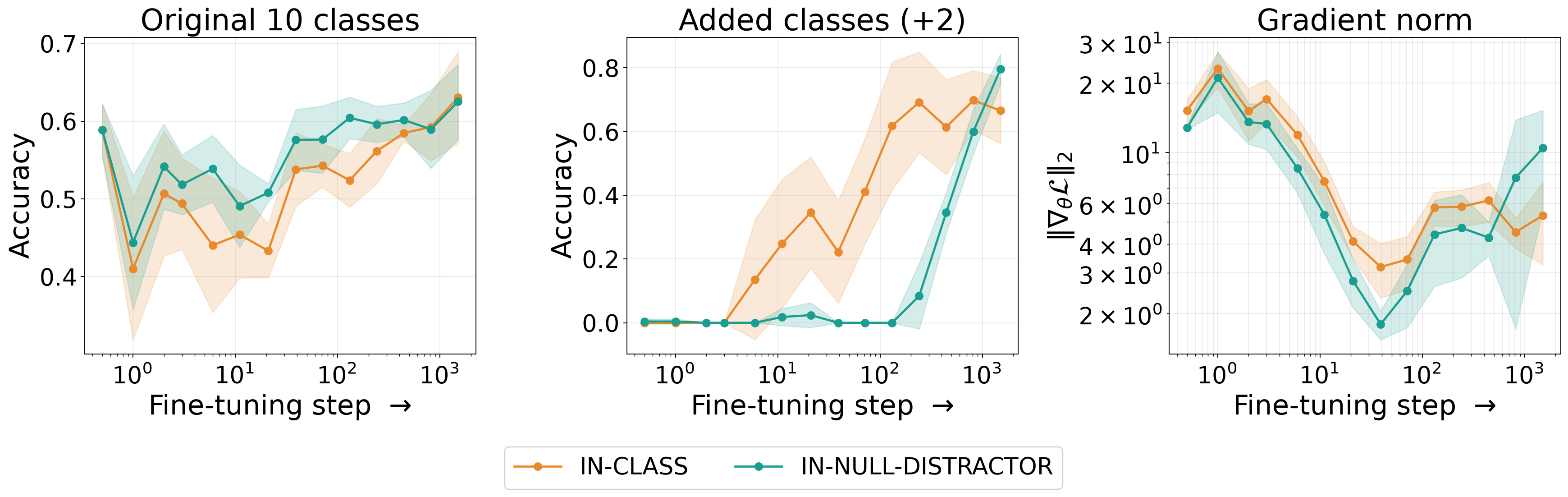}
        \caption{ReLU, depth 9, inputs projected $\mathbb{R}^6\!\to\!\mathbb{R}^4$}
        \label{fig:depth-relu-proj6to4-d9}
    \end{subfigure}
    \caption{Continual-learning summary when model inputs are projected as $\mathbb{R}^6\!\to\!\mathbb{R}^4$ and $\mathbb{R}^6\!\to\!\mathbb{R}^6$, using fixed random projections. Plots report original 10 classes / Added classes / Gradient norm.
    For the ReLU with various depths.   All results are averaged across 5 seeds.}
    \label{fig:depth-relu-proj}
\end{figure}

\paragraph{Input-projection robustness check.} To rule out the model "memorizing" channels, we perform the same experiment when the $\mathbb{R}^6$ input is projected into a lower dimensionality via a random matrix. We construct a fixed, non-trainable random Gaussian projection $P$ applied before the MLP, $f(x) = \mathrm{MLP}(Px)$, and repeat the depth sweep for $P:\mathbb{R}^6\to\mathbb{R}^4$ — a lossy, dimensionality-reducing projection and one more sweep for  $P:\mathbb{R}^6\to\mathbb{R}^6$. Table~\ref{tab:gap-projection} reports $\bar\Delta$ for  $\mathbb{R}^6\to\mathbb{R}^4$ setting, and Figure~\ref{fig:depth-relu-proj} shows the corresponding curves alongside the $\mathbb{R}^6\to\mathbb{R}^6$ case. The depth trend persists even though base accuracy under the lossy $\mathbb{R}^6\to\mathbb{R}^4$ projection is itself degraded; convergence for new IN-NULL classes still slows down with model depth.

\begin{figure}[ht]
    \centering
    \begin{subfigure}{0.85\linewidth}
        \includegraphics[width=\linewidth]{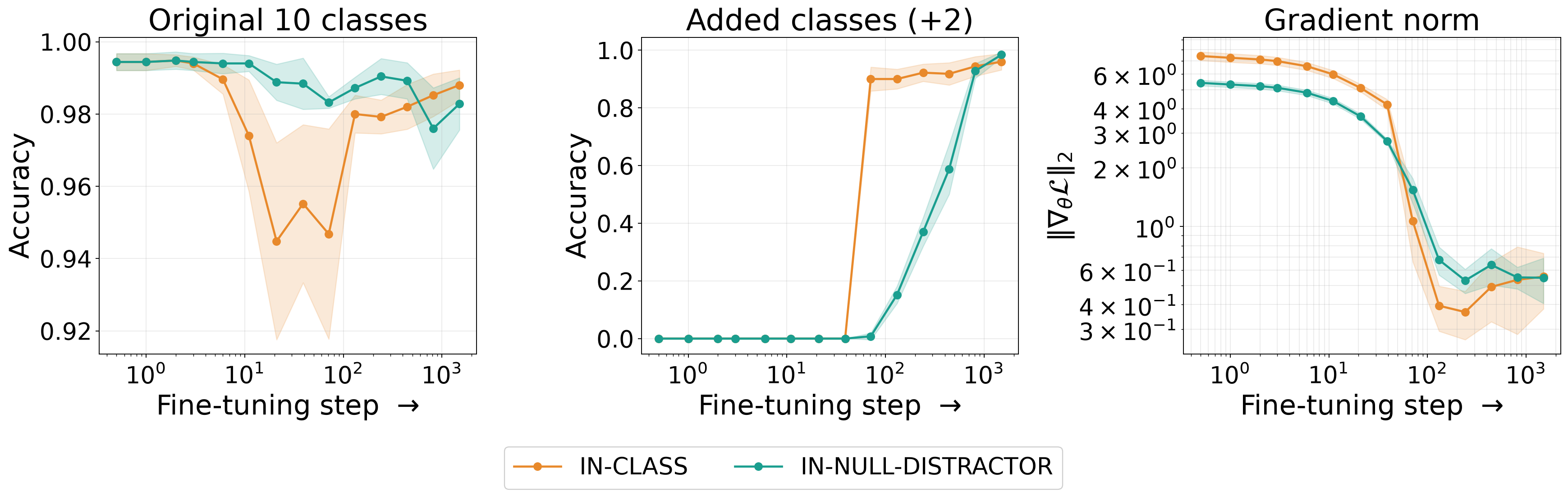}
        \caption{ELU, depth 3}
        \label{fig:depth-elu-d3}
    \end{subfigure}
    \begin{subfigure}{0.85\linewidth}
        \includegraphics[width=\linewidth]{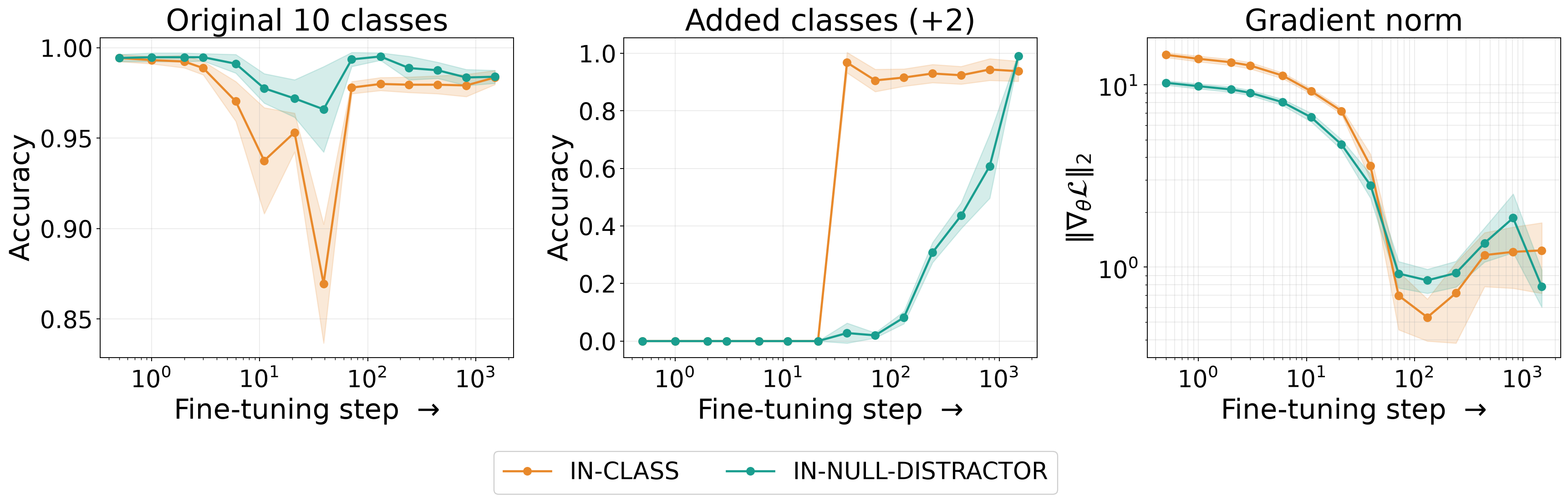}
        \caption{ELU, depth 5}
        \label{fig:depth-elu-d5}
    \end{subfigure}
    \begin{subfigure}{0.85\linewidth}
        \includegraphics[width=\linewidth]{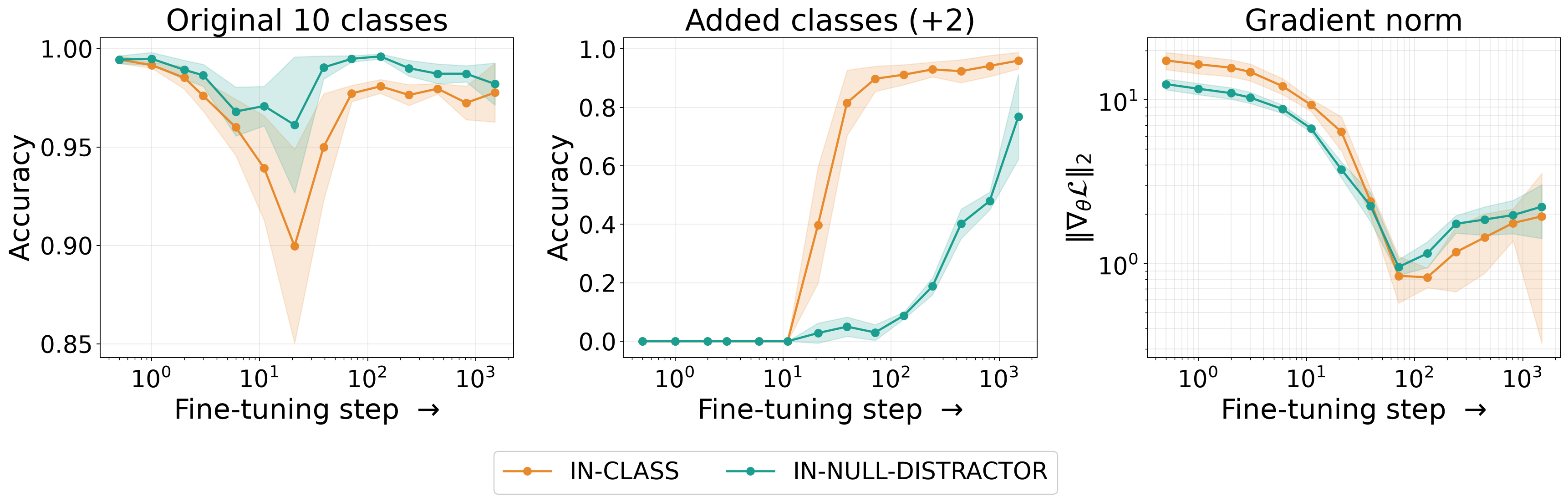}
        \caption{ELU, depth 7}
        \label{fig:depth-elu-d7}
    \end{subfigure}
    \begin{subfigure}{0.85\linewidth}
        \includegraphics[width=\linewidth]{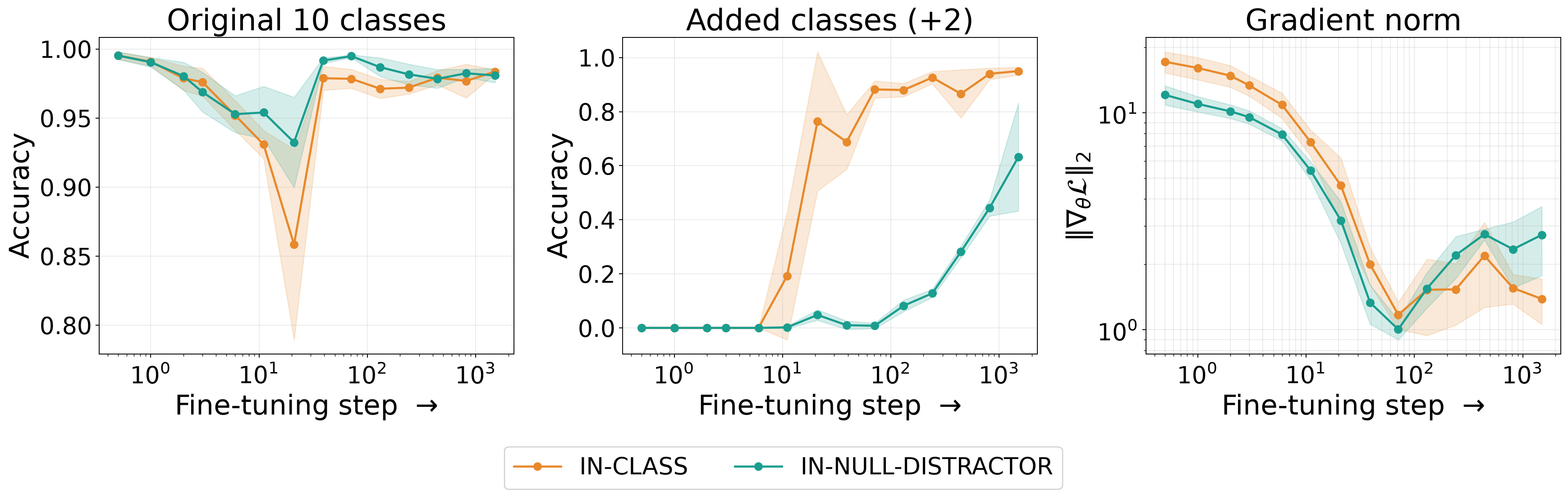}
        \caption{ELU, depth 9}
        \label{fig:depth-elu-d9}
    \end{subfigure}
    \caption{Continual-learning summary. Plots report original 10 classes / Added classes / Gradient norm.
    For the ELU with various depths. As depth increases models require more iterations to adjust for new IN-NULL classes. All results are averaged across 5 seeds.}
    \label{fig:depth-elu}
\end{figure}

\begin{figure}[ht]
    \centering
    \begin{subfigure}{0.85\linewidth}
        \includegraphics[width=\linewidth]{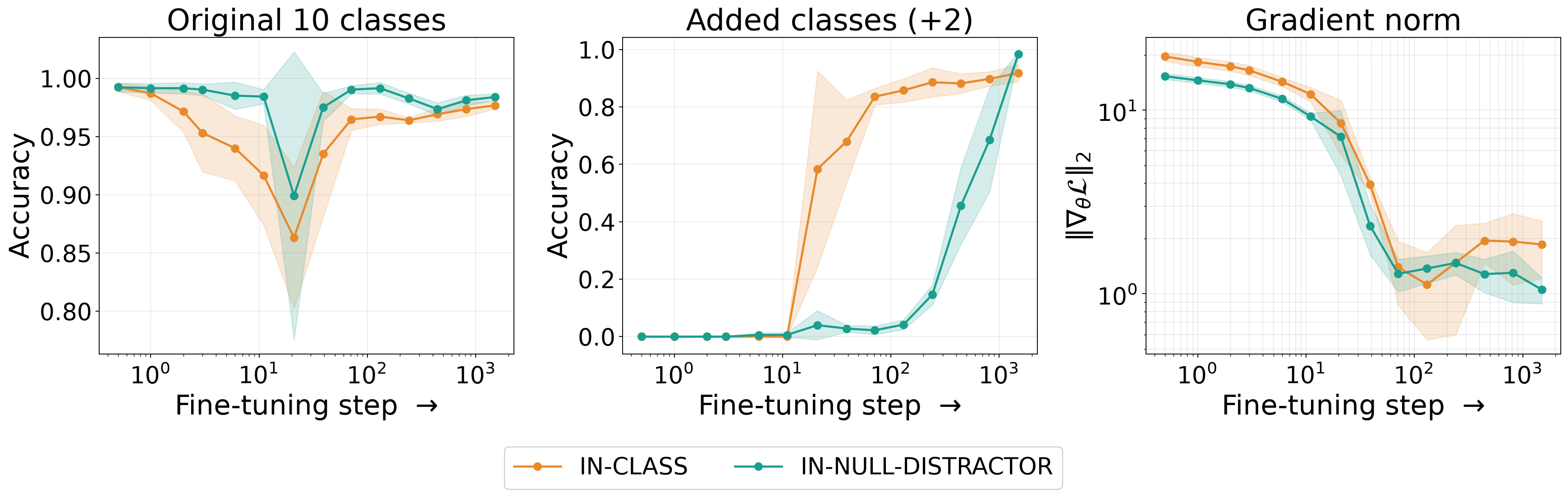}
        \caption{ReLU, depth 5}
        \label{fig:depth-relu-d5}
    \end{subfigure}
    \begin{subfigure}{0.85\linewidth}
        \includegraphics[width=\linewidth]{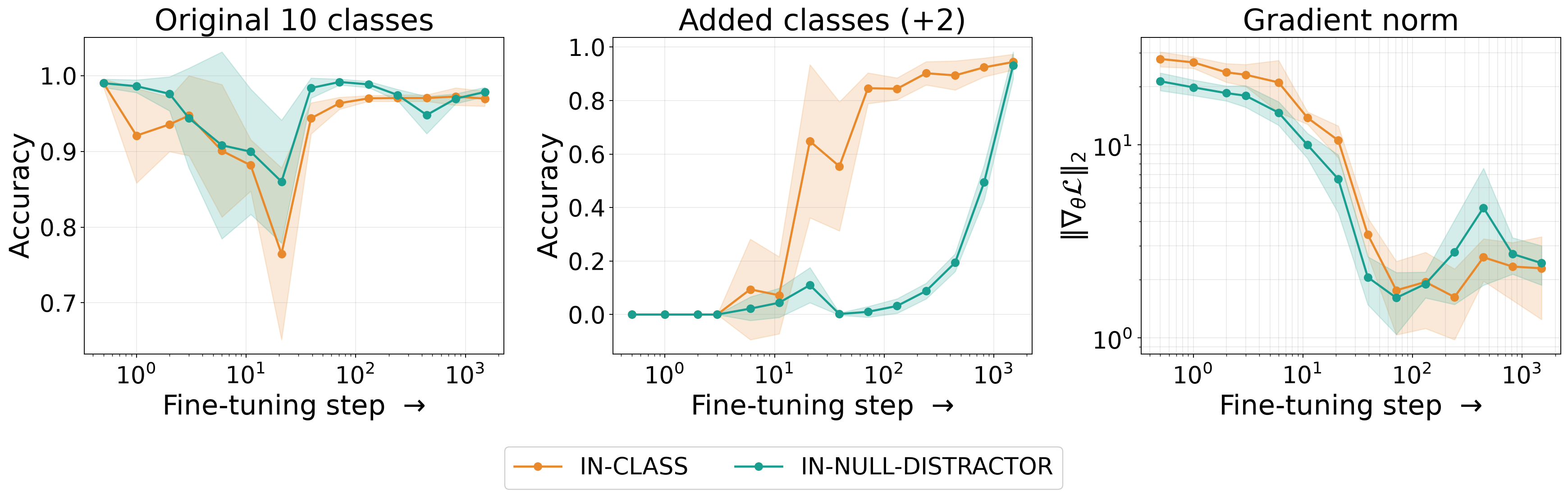}
        \caption{ReLU, depth 7}
        \label{fig:depth-relu-d7}
    \end{subfigure}
    \begin{subfigure}{0.85\linewidth}
        \includegraphics[width=\linewidth]{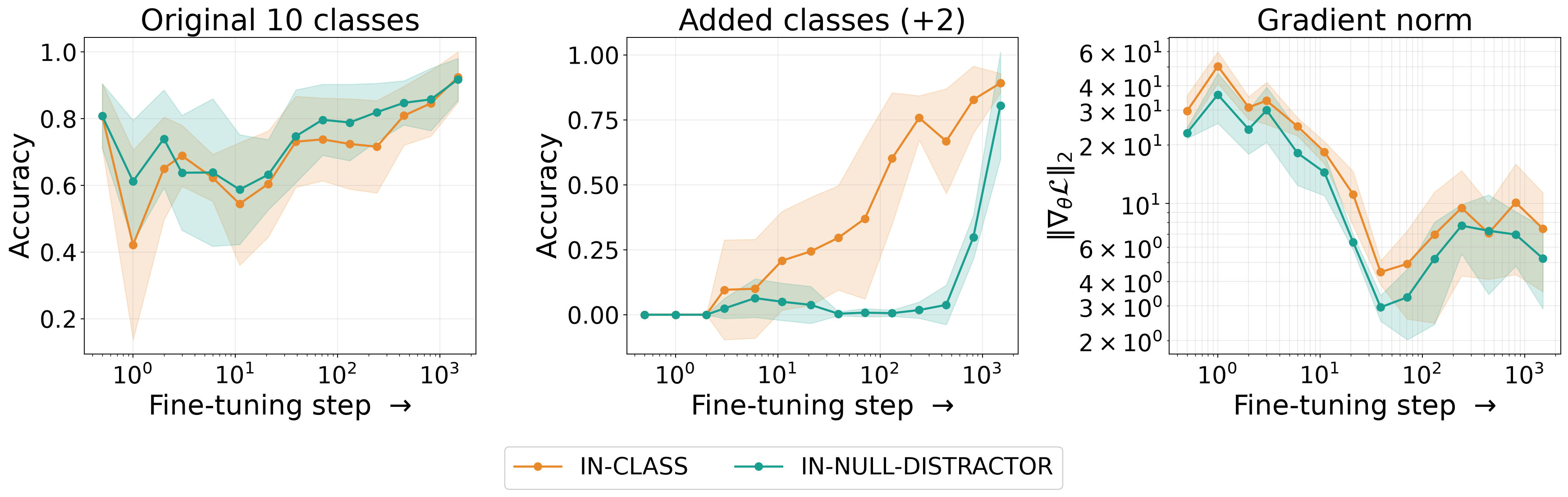}
        \caption{ReLU, depth 9}
        \label{fig:depth-relu-d9}
    \end{subfigure}
    \caption{Continual-learning summary. Plots report original 10 classes / Added classes / Gradient norm.
    For the ReLU with various depths. As depth increases models require more iterations to adjust for new IN-NULL classes. All results are averaged across 5 seeds.}
    \label{fig:depth-relu}
\end{figure}

\clearpage
\section{Technical Details}
\label{app:technical}

This appendix collects the training and evaluation setups. Appendix~\ref{sec:toy_details} covers the low-dimensional toy networks used for the qualitative $\varepsilon$-tube and local-basis visualizations in the main text (Figures~\ref{fig:model_var_epsilon_tubes} and~\ref{fig:local_basis}). Appendix~\ref{sec:synth-setup} covers the synthetic codebook task, which underlies both the synthetic branch of the rank-contraction result (Appendix~\ref{app:j_rank}) and the continual-learning experiments (Appendix~\ref{app:continual_learning}). Appendix~\ref{app:real_train} covers the MNIST/CIFAR-10 training runs, which underlie both the real-data branch of the rank-contraction result (Appendix~\ref{app:j_rank}) and the within-class/between-class sensitivity result (Appendix~\ref{app:class_displacement}).

\subsection{Toy Model Visualizations}
\label{sec:toy_details}

For the visualizations used in Figs.~\ref{fig:model_var_epsilon_tubes} and~\ref{fig:local_basis}, trained networks were used. The training data are points from $\mathbb{R}^2$ uniformly placed on the unit circle, with the classes of the points alternating. The networks are fully connected ReLU (or ELU) networks with two hidden layers of width~20. Training used the Adam algorithm with parameters $\beta_1 = 0.9$, $\beta_2=0.999$, with a linear decrease of the learning rate from $0.03$ to $0$, and the cross-entropy loss function. The number of epochs was $3000$, with weight decay $=0.0001$. The accuracy of the trained models is $100\%$.

\subsection{Synthetic Codebook Experiments: Setup}
\label{sec:synth-setup}

\paragraph{Model.}
A plain MLP $6\!\to\!64\!\to\!64\!\to\!64\!\to\!K$, affine layers with bias,
\textbf{ReLU} activations, \emph{no} normalisation, dropout, or skip
connections ($\approx 9.4\text{k}$ parameters at $K{=}10$; PyTorch default
Kaiming-uniform init). 

\paragraph{Optimisation.}
\begin{center}
\begin{tabular}{ll}
\toprule
Optimiser   & Adam, lr $10^{-3}$, $(\beta_1,\beta_2)=(0.9,0.999)$, $\epsilon=10^{-8}$, no weight decay \\
Loss        & cross-entropy \\
Batch size  & $128$ \\
Steps      & 800 for initial  training and $1350$--$1650$ for fine-tuning, depends on $|c|$ \\
Seeds       & $5$ - independent data, init, and minibatch order \\
\bottomrule
\end{tabular}
\end{center}

\paragraph{Codebook and inputs.}
We fix a codebook of $8$ base vectors $v_1,\dots,v_8\in\mathbb{R}^2$ at angles
$\{k\pi/8\}_{k=0}^{7}$ scaled to norm $1.5$, with a sign this yields $16$
realizable signed codes $\{\pm c_i\}$. Every input is
$x=[\,x_{\text{2d}},\,\text{code}_a,\,\text{code}_b\,]\in\mathbb{R}^{6}$, where
$\text{code}_a,\text{code}_b$ are drawn i.i.d.\ uniformly from the $16$ signed
codes (two independent \emph{nuisance} slots). There are $10$ base classes with
$100$ train / $50$ test samples each.
Class prototypes $p_c$ are evenly spaced on a
radius-$0.7$ ring and $x_{\text{2d}}=p_c+\varepsilon$,
$\varepsilon\sim\mathcal{N}(0,0.07^2 I_2)$.

\subsection{Training Models On Real Data}
\label{app:real_train}

For other experiments we evaluate two datasets, MNIST and CIFAR-10, with several architectures. On MNIST we train plain ReLU MLPs of depth 3 (784$\to$256$\to$128$\to$64$\to$10) and depth 6 (784$\to$[256]$^{\times6}\to$10), and a residual MLP whose blocks take the form $\mathrm{ReLU}(x + W_2\,\mathrm{ReLU}(W_1 x))$, with an input projection to width 256, a residual block at width 256, a downsample to width 128, and a second residual block at width 128 before the output head. On CIFAR-10 we train a 6-layer MLP (3072$\to$[256]$^{\times6}\to$10) and a CIFAR-adapted ResNet18 (3$\times$3 stride-1 stem, no max-pool, trained from random initialization) with its standard 64/128/256/512 channel progression. All models use the Adam optimizer (learning rate $10^{-3}$) with cross-entropy loss and a constant learning rate; no data augmentation is used. The MLPs use batch size 256; the ResNet18 uses batch size 128. MNIST MLPs are trained for 3 epochs, CIFAR-10 MLPs for 10 epochs, and the ResNet18 for 20 epochs.

\clearpage
\section{Formal development}
\label{sec:formal}

The Lean development is included as arXiv ancillary code in \texttt{anc/lean/} and is available in the \href{https://github.com/diff7/Neural-Null-Spaces}{GitHub repository}. It uses Lean~4.35.0 and Mathlib revision 56a0058. It contains 47 theorems, none using \texttt{sorry}, and each depends only on \texttt{propext}, \texttt{Classical.choice} and \texttt{Quot.sound}.

Most of the mathematical content is taken from Mathlib and is not re-proved here: rank–nullity (\texttt{LinearMap.finrank\_range\_add\_finrank\_ker}), the inclusion of kernels under composition (\texttt{LinearMap.ker\_le\_ker\_comp}), the rank of a sum (\texttt{LinearMap.range\_add\_le}), the submodularity of dimension (\texttt{Submodule.finrank\_add\_le\_finrank\_add\_finrank}) and the affine structure itself (\texttt{AffineMap}). What the development adds is the connection between them:

\begin{itemize}[itemsep=2pt, topsep=2pt, parsep=0pt, leftmargin=*]
\item The network side, end to end. A ReLU network is a list of layers, its activation pattern is computed from the input rather than assumed (\texttt{masksAt}), and \texttt{actual\_adjacent\_cells\_kernel\_matching} states the codimension-one bound of Theorem~\ref{thm:kernel_matching} for two inputs whose patterns differ in a single unit. Rank is constant on a cell, and adjacent cells differ in rank by at most one.
\item The cell as a set. It is invariant along the kernel of the layer (\texttt{cell\_add\_ker}), hence a union of cosets of that kernel, with thickness $d_{\text{in}} - \operatorname{rank}$.
\item The level set of an affine map, and the $\varepsilon$-tube inside a cell: the first is a coset of the kernel (\texttt{levelSet\_eq\_add\_ker}) whose dimension is exactly $d_{\text{in}} - \operatorname{rank}$ by rank--nullity (\texttt{levelSet\_finrank}); the second is the preimage of a ball, invariant along the kernel (\texttt{tube\_cylinder}) and equal to a union of its cosets (\texttt{tube\_eq\_union\_cosets}).
\item Depth accumulates invariance: the kernel of a prefix sits inside the kernel of the whole network (\texttt{layersAt\_depth\_kernel\_mono}).
\end{itemize}

What is not covered, and why:
\begin{itemize}[itemsep=2pt, topsep=2pt, parsep=0pt, leftmargin=*]
\item Layers of different widths. The formalisation uses a single width; the rank and kernel results are stated for arbitrary finite-dimensional spaces, so what is missing is the bookkeeping of a dependent stack.
\item The global claim that the preimage is a manifold. Inside a cell the exact statement above replaces it; globally it is the constant-rank level-set theorem of \citet{Lee2013Smooth}, and Mathlib has no rank theorem.
\item The number of activation cells. It is the arrangement bound of \citet{Zaslavsky1975}, and Mathlib has no arrangement theory.
\item Definition~3 in full: maximal open connected cells. Convexity is proved, but the open variant is not literally topologically open in this formulation.
\end{itemize}

\texttt{Core.lean} gives a reading order and \texttt{NullSpaceAll.lean} holds the whole development in one file.

\end{document}

%% file: math_commands.tex
\usepackage{amsmath,amsfonts,bm}

\def\eqref#1{equation~\ref{#1}}

\def\1{\bm{1}}

\DeclareMathAlphabet{\mathsfit}{\encodingdefault}{\sfdefault}{m}{sl}
\SetMathAlphabet{\mathsfit}{bold}{\encodingdefault}{\sfdefault}{bx}{n}

